\documentclass[10pt,twocolumn,letterpaper]{article}

\usepackage[pagenumbers]{cvpr}

\usepackage{cuted} 

\usepackage{currfile} 

\usepackage{caption} 

\usepackage{microtype}

\usepackage{amsthm}
\newtheorem{proposition}{Proposition}
\newcommand{\R}{\mathbb{R}}

\newcommand{\abs}[1]{\left\lvert #1\right\rvert}
\newcommand{\norm}[1]{\left\lVert #1\right\rVert}
\newcommand{\ip}[2]{\left\langle #1,#2\right\rangle}
\newcommand{\avg}[1]{\mathcal{A}_{#1}}

\newcommand{\Xpix}{X^{\mathrm{pix}}}
\newcommand{\Xmono}{X^{\mathrm{mono}}}
\newcommand{\Xocs}{X^{\mathrm{ocs}}}
\newcommand{\tpar}{\parallel}
\newcommand{\best}[1]{\textbf{#1}}
\newcommand{\second}[1]{\underline{#1}}

\newtheorem{lemma}{Lemma}

\definecolor{cvprblue}{rgb}{0.21,0.49,0.74}
\usepackage[pagebackref,breaklinks,colorlinks,allcolors=cvprblue]{hyperref}

\def\confName{}
\def\confYear{}

\title{CondScat: Orientation-Conditioned Wavelet Scattering for Ultra-Lightweight Crack Segmentation}

\author{Dariush Amirkhani\\
Independent Researcher\\
{\tt\small damirkhani@laurentian.ca}
}

\begin{document}
\maketitle

\begin{abstract}
Modern crack segmentation networks learn every spatial filter from data. CNN,
Transformer, and Mamba backbones with millions of parameters spend much of
their capacity rediscovering properties of thin structures that signal
processing already describes in closed form: local symmetry, polarity,
orientation, and continuity along a curve. We propose a different way to
build a segmentation network, which we call \emph{measurement-first}: the
spatial analysis is computed by fixed operators whose behavior can be proved,
and learning is restricted to a small trunk that mixes these measurements and
adds context. Our instance of this design, CondScat, combines two weight-free
paths. A Monogenic Measurement Path computes phase symmetry, phase congruency,
and a dark-line index that separates a dark line from a step edge such as a
shadow border. Orientation-Conditioned Scattering filters each oriented
first-order response only along and across its own orientation, which
measures whether a structure continues or ends. We prove that both paths are
invariant to global exposure, that the parity separates lines from edges
independently of contrast and orientation, and that the scattering cascade is
non-expansive. The smallest model has 15{,}280 learnable parameters (61\,kB),
requires 0.45\,GFLOPs at $512\times512$, and processes an image in about
4\,ms. On a public four-dataset benchmark it surpasses all eight published
methods, including the state-space models SCSegamba and MixerCSeg, in all 16
metric columns while being 166 to 4{,}177 times smaller; a 162K-parameter
version is best in every column. Under controlled retraining with identical
recipes it matches both state-space models. We report the full ablation, a
study of cast shadows, pretraining and transfer experiments, and the proofs,
and we discuss how the same design applies to other thin, oriented
structures.
\end{abstract}

\begin{figure}[t]
  \centering
  \includegraphics[width=\linewidth]{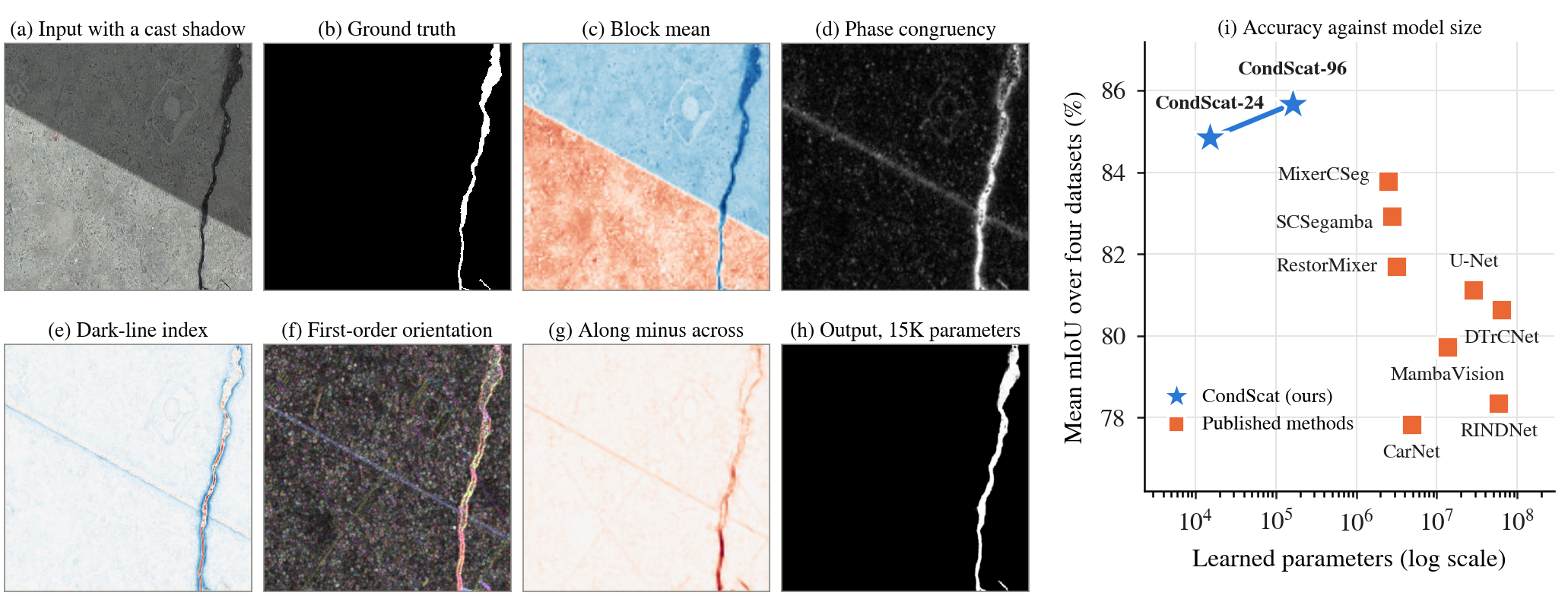}
\caption{CondScat on a crack image with a synthetic cast shadow. Given the
input (a) and ground truth (b), the block mean of the pixel path (c) marks
both the shadow and the crack as dark (blue). The weight-free front end
separates them through phase congruency (d), the dark-line index (e) with
opposite signs on the crack (red) and on the shadow border (blue), the
first-order orientation (f), and along-minus-across scattering (g). A
15{,}280-parameter trunk then recovers the crack (h); on the four-dataset
benchmark of~\cite{mixercseg} it surpasses all eight published methods (i).}
  \label{fig:teaser}
\end{figure}

\section{Introduction}
\label{sec:intro}

Pixel-level segmentation of thin, curvilinear structures is needed for the
automated inspection of pavements, bridges, tunnels, and buildings. Engineers
measure the width, length, and branching of a crack to judge the condition of
a structure, so a bounding box or an image label is not enough. Cracks are
often one to three pixels wide, irregular, and partly broken; they are easily
confused with cast shadows, joints, stains, and surface texture; and the same
model has to work on different materials and under changing illumination,
often on embedded or mobile hardware~\cite{Amirkhani24,Aung26}.

The field has answered these difficulties mostly with larger learned models.
Early pipelines based on edge detection, thresholding, and wavelet
analysis~\cite{Ai2023,Li2023} and classical learning with engineered
descriptors~\cite{Hamishebahar2022} are interpretable but fail under strong
surface heterogeneity and uneven illumination. Convolutional neural networks
(CNNs) learn hierarchical multi-scale features~\cite{jing2024complex,ournet,Lang2024},
but their finite receptive fields require deep encoders to follow long,
branching cracks. Vision Transformers model long-range dependencies with
self-attention~\cite{Xie2021,Liu2023}, alone or combined with
convolutions~\cite{amirkhani2025cracksight,zim2025efficientcracknet}, at a cost
that grows quadratically with the number of tokens. Mamba-based state space
models reach linear complexity~\cite{scsegamba,crackssm,mixercseg}, but they
flatten the 2D feature map into 1D scans and still learn their spatial filters
inside backbones of several million parameters. Generative and diffusion
models~\cite{zhong2024pavement,ma2024upcracknet,zhang2024crackdiff} and
promptable foundation models~\cite{kirillov2023segment,luddecke2022image,lai2024lisa}
address label scarcity and zero-shot use with tens of millions to billions of
parameters.

Most recent progress follows the same pattern: a learned backbone is kept, and
a module is added or replaced, for example a new attention block, a new scan
order, or a new fusion stage. Each step is useful, but the basic assumption
stays the same: \emph{every spatial filter has to be learned from data}. For
cracks this assumption is expensive. The properties that make a crack a crack
are not unknown. A crack is locally an even-symmetric dark valley, a shadow
border is an odd-symmetric step, and an elongated structure persists along
its tangent and is narrow across its normal. Harmonic analysis describes
these properties in closed form through the monogenic
signal~\cite{felsberg_monogenic}, phase congruency~\cite{kovesi_pc}, and
wavelet scattering~\cite{mallat_scattering,bruna_scattering}. A learned
backbone has to rediscover them from a few hundred labeled images, and
nothing guarantees that it does so in a way that is stable to exposure,
contrast, or orientation.

In this paper we ask a different question: \emph{what happens if the spatial
analysis is not learned at all?} We build a segmentation network in which all
spatial measurement is done by fixed operators whose properties can be proved,
and in which learning is limited to a small trunk that combines the
measurements, adds regional context, and makes the pixel decision. We call
this design \emph{measurement-first}. It is not a module that can be added to
an existing backbone; it replaces the role of the backbone. The learned part
no longer has to find out what a line, an edge, or an orientation is; it only
has to decide which combination of measured evidence is a crack in a given
context.

Our instance of this design is CondScat. Two weight-free paths compute $46$
channels on the quarter-resolution grid. The Monogenic Measurement Path (MMP)
measures cross-sectional symmetry and polarity at three scales; it maps the
centerline of a dark crack and the border of a shadow to opposite extremes of
a parity channel and of a dark-line index, independently of contrast and
orientation. Orientation-Conditioned Scattering (OCS) applies second-order
wavelets to each first-order oriented response only along and across its own
orientation. Standard scattering pairs every orientation with every other
orientation; conditioning keeps the two directions that describe a
curvilinear structure, so it measures whether a structure continues, ends, or
branches, with linear rather than quadratic growth in the number of paths. A
lossless pixel path keeps the raw colors available. A trunk of $15$K to
$162$K parameters, operating only at quarter resolution or coarser, produces
the segmentation.

The result is a segmentation network that is 166 to 4{,}177 times
smaller than the published crack models it is compared with and more accurate than all of them on a
public benchmark. Because the front end is analytical, its behavior can be
stated as theorems: exposure invariance, separation of lines from edges,
directional selectivity, and non-expansive stability. Because it has almost
no parameters, it trains in minutes and runs in milliseconds.

Our contributions are:
\begin{itemize}
\item We propose \textbf{measurement-first segmentation}: all spatial analysis
is done by fixed, provably stable operators, and only a small mixing trunk is
learned. We describe the principle and how it applies to other targets
(\cref{sec:principle,sec:discussion}).
\item We introduce the \textbf{Monogenic Measurement Path} and
\textbf{Orientation-Conditioned Scattering}, a weight-free front end of $46$
channels, and \textbf{CondScat}, a complete network with $15{,}280$ learned
parameters (\cref{sec:method}).
\item We \textbf{prove} exposure invariance, a soft-shadow bound,
line-versus-edge separation, directional selectivity, and non-expansive
stability of the front end (\cref{sec:method}, \cref{app:proofs}).
\item On the \textbf{four-dataset public benchmark}~\cite{mixercseg},
CondScat-24 surpasses all eight published methods in all 16 metric columns
with $166$ to $4{,}177$ times fewer parameters, and CondScat-96 is best in
every column. Under \textbf{controlled retraining} on a photograph-disjoint
split it matches both state-space models, and multi-seed ablations, a cast
shadow study, and pretraining and transfer experiments characterize the design
(\cref{sec:experiments}).
\end{itemize}

\section{Related Work}
\label{sec:related}

\noindent\textbf{Learned crack segmentation.}
DeepCrack~\cite{deepcrack_liu} fuses multi-scale convolutional features, and
CNN designs such as CarNet~\cite{carnet} reduce cost through lightweight
encoders. Edge-aware networks such as RINDNet~\cite{rindnet} and
JTFN~\cite{jtfn} model boundaries and topology explicitly. Transformer and
hybrid models, including SegFormer~\cite{Xie2021}, DTrCNet~\cite{dtrcnet},
CrackSight~\cite{amirkhani2025cracksight}, and
EfficientCrackNet~\cite{zim2025efficientcracknet}, use attention for long-range
context. State space models are the most recent direction: VMamba~\cite{vmamba}
and MambaVision~\cite{mambavision} introduced visual selective scans,
SCSegamba~\cite{scsegamba} combines gated scans with structure-aware
attention, CrackSSM~\cite{crackssm} uses dynamic scanning, and
MixerCSeg~\cite{mixercseg} mixes decoupled Mamba attention with convolutions
in an efficient encoder. RestorMixer~\cite{restormixer} mixes heterogeneous
operators for dense prediction. All of these models learn their spatial
filters from data; CondScat computes them.

\noindent\textbf{Wavelet scattering and structured filters.}
The scattering transform cascades wavelet convolutions and modulus
nonlinearities into representations that are stable to deformations and
invariant to translations~\cite{mallat_scattering,bruna_scattering}.
Roto-translation scattering~\cite{sifre_rotation} adds rotation invariance, hybrid
networks~\cite{oyallon_hybrid} replace the first learned layers by scattering,
and parametric scattering~\cite{gauthier2022parametric} learns the wavelet
parameters. Structured receptive fields~\cite{jacobsen2016structured} and
Gabor convolutional networks~\cite{luan2018gabor} constrain learned filters to
analytic families, and steerable filters~\cite{freeman1991steerable} compute
oriented responses from a few basis filters. These works target image
classification, where coarse spatial averaging is acceptable, and most of them
still learn the filters. Riesz networks~\cite{riesznet} replace every
convolution by fixed Riesz transforms followed by learned channel mixing to
obtain scale invariance, and apply this to cracks in tomographic images of
concrete. OCS differs from all of them in two ways: it keeps the full spatial
resolution of the quarter grid, and it conditions the second-order filters on
the first-order orientation, keeping $2L$ paths instead of $L^2$.

\noindent\textbf{Local phase, symmetry, and line detection.}
The monogenic signal~\cite{felsberg_monogenic} extends the analytic signal to
2D through the Riesz transform and yields local amplitude, phase, and
orientation. Phase congruency~\cite{kovesi_pc} detects features where Fourier
components agree in phase, independently of contrast, and log-Gabor
filters~\cite{field_loggabor} give band-pass responses with an even spectral
shape on a logarithmic frequency scale. Hessian-based vesselness
filters~\cite{frangi1998} detect tubular structures from second derivatives.
These operators were used mainly as hand-crafted detectors. The MMP turns them
into normalized, contrast-invariant channels that a learned trunk reads
directly, and the separation of lines from edges becomes a property that can
be proved.

\noindent\textbf{Illumination invariance.}
Log-chromaticity and related intrinsic representations remove shadows by
projecting out the illumination~\cite{finlayson2006}. CondScat uses the
multiplicative image model in a simpler form: the log-luminance turns
exposure into an additive constant, which every zero-mean filter removes. We
study the trade-off between illumination invariance and accuracy in
\cref{sec:shadows}.

\section{Measurement-First Segmentation}
\label{sec:principle}

This section states the design principle behind CondScat in general terms,
before the specific operators of \cref{sec:method}.

\noindent\textbf{Learned versus computed spatial analysis.}
A dense prediction network can be written as $f=h\circ g$, where $g$ maps the
image to a feature tensor and $h$ maps features to the output. In current
segmentation networks both $g$ and $h$ are learned, and $g$ holds most of the
parameters and almost all of the spatial filters. Improving such a network
usually means changing a part of $g$: a new attention block, a new scan order,
a new skip connection. The question of \emph{what} $g$ should measure is left
to training.

In a measurement-first network, $g$ is fixed. It is built from operators
chosen for the target, and it has three properties:
\begin{enumerate}
\item \textbf{Each attribute of the target has a closed-form detector.} The
target is described by a short list of geometric or photometric attributes,
for a crack: thin, dark, elongated. Each attribute is measured by an operator
with a known response, for example a symmetry ratio or an oriented second-order
coefficient.
\item \textbf{The invariances are proved, not hoped for.} Exposure, contrast,
orientation, and small perturbations change the measurements in a way that
can be bounded. These guarantees hold on every image, including images unlike
the training set.
\item \textbf{The learned part only mixes.} The trainable network $h$ combines
measurements across channels, adds regional context, and makes the pixel
decision. It does not need large spatial filters, because the spatial
analysis has already been done.
\end{enumerate}

\noindent\textbf{Why this is not another module.}
Adding a fixed feature to a learned backbone, for example an edge map as an
extra input channel, leaves the backbone in charge of the spatial analysis,
and the parameter count and the training data needed stay about the same. In
a measurement-first network the computed paths \emph{replace} the learned
backbone: in CondScat only $1{,}584$ of the $15{,}280$ parameters sit in
spatial filters, and all of them are $3\times3$ depthwise kernels on the
quarter grid or coarser. The rest of the parameters perform $1\times1$ channel
mixing and normalization. The consequence is visible in every result of
\cref{sec:experiments}: accuracy does not grow with width beyond about
$162$K parameters (\cref{tab:own_harness}), and a model with $15$K parameters
outperforms models with millions.

\noindent\textbf{What has to be designed.}
The work moves from architecture search to the choice of measurements. For a
new target one has to decide (i) which attributes separate the target from its
typical confusers, (ii) which operator measures each attribute with the
required invariance, and (iii) at which resolution the measurements are
handed to the trunk. For cracks, the confusers are shadows, joints, stains,
and texture, and the answers are symmetry and polarity (MMP), continuity
along a direction (OCS), and the quarter grid. \cref{sec:discussion} discusses
how the same choices look for other thin structures.

\noindent\textbf{What the principle does not claim.}
A fixed front end can only measure what was designed into it. Context,
semantics, and the distinction between a crack and a crack-like structure
still come from the learned trunk and from the training data, and the raw
pixels remain available through a lossless path for everything the
measurements do not cover. The claim is narrower and testable: for structures
whose local geometry is known, computing that geometry is more efficient than
learning it.

\section{CondScat}
\label{sec:method}

\begin{figure*}[t]
\centering
\includegraphics[width=0.92\textwidth]{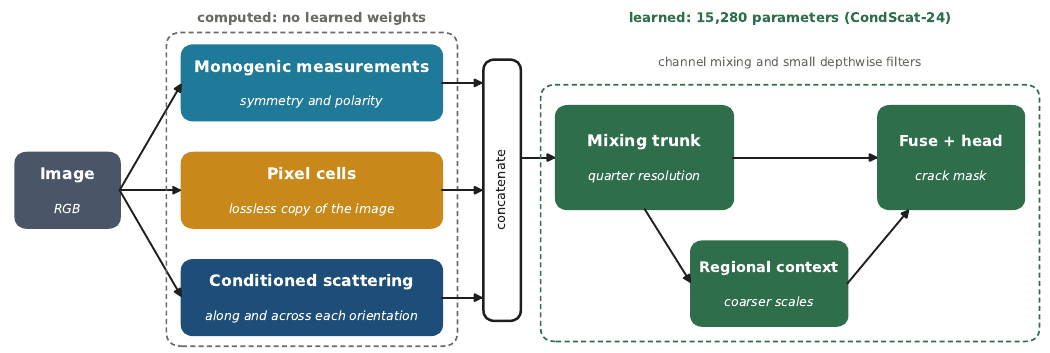}
\caption{Overview of CondScat. Three computed paths with no learned weights
describe the image on a quarter-resolution grid: monogenic measurements of
cross-sectional symmetry and polarity, a lossless copy of the pixels, and
conditioned scattering along and across each orientation. A small learned
trunk mixes these measurements, adds regional context from coarser scales, and
predicts the crack mask ($15{,}280$ parameters for CondScat-24).}
\label{fig:arch}
\end{figure*}

A crack is a \emph{thin}, \emph{dark}, \emph{elongated} filament. CondScat
measures each of these attributes with a fixed operator and learns only how to
combine them.

\subsection{Overview and photometric model}
\label{sec:overview}

Let $I\in[0,1]^{3\times H\times W}$ be an RGB image on the pixel grid
$\Omega$. For a stride $r$, $\avg{r}$ denotes non-overlapping $r\times r$
block averaging onto the coarser grid $\Omega_r$ of size
$(H/r)\times(W/r)$. Three parallel paths map $I$ onto the quarter grid
$\Omega_4$ without learnable weights (\cref{fig:arch}): the pixel path
$\Xpix$ ($48$ channels), the Monogenic Measurement Path $\Xmono$ ($14$
channels), and the Orientation-Conditioned Scattering path $\Xocs$ ($32$
channels). Their concatenation
$X=[\Xpix,\Xmono,\Xocs]\in\R^{94\times H/4\times W/4}$ is mapped by a learned
trunk of width $c$ to a full-resolution logit map $Z$, and the crack
probability is $P=\operatorname{sigmoid}(Z)$. We call $\Xmono$ and $\Xocs$ the
\emph{computed paths}.

\noindent\textbf{Log-luminance.}
Both computed paths operate on the log-luminance
\begin{equation}
J=\log\max(\ell,\delta),
\label{eq:logl}
\end{equation}
where $\ell$ is the luminance of $I$ and the small floor $\delta$ protects dark
pixels. If the observed luminance is the product of reflectance and
illumination, the logarithm turns illumination into an additive term, and the
constant part of that term is removed by every zero-mean filter. Wherever the
computed paths take the magnitude of a vector or complex response $v$, they use
a smooth regularized modulus $\abs{v}_\epsilon$ that vanishes at $v=0$, is
$1$-Lipschitz, and differs from $\norm{v}_2$ by at most $\sqrt\epsilon$
(\cref{app:proofs}).

\begin{proposition}[Exposure invariance and soft-shadow bound]
\label{prop:exposure}
Let $\psi$ be a real or complex discrete filter with $\sum_q\psi(q)=0$,
applied with replicate or reflect extension, and let $\ell'=a\,\ell$ with
$\ell,\ell'\ge\delta$, so that $J'=J+\log a$.
\textup{(i)} If the gain $a>0$ is constant over the image, then
$J'\star\psi=J\star\psi$, and all $46$ channels of $\Xmono$ and $\Xocs$ are
unchanged.
\textup{(ii)} If $\log a$ is $G$-Lipschitz on $\Omega$, then under replicate
extension
\begin{equation}
\big\lVert\,\abs{J'\star\psi}_\epsilon-\abs{J\star\psi}_\epsilon\,\big\rVert_\infty
\le G\,M_1(\psi),
\label{eq:m1}
\end{equation}
where $M_1(\psi)=\sum_q\norm{q}_2\,\abs{\psi(q)}$ is the first absolute
moment of $\psi$.
\end{proposition}

\noindent
A global change of exposure therefore has no effect on the computed paths, and
a smooth illumination change such as a soft penumbra perturbs the first-order
wavelet moduli only in proportion to its spatial rate $G$, not to its total
darkness. A sharp shadow border is a step in $J$ and has to be separated from a
crack by its symmetry, which is the task of the next path.

\subsection{Monogenic Measurement Path}
\label{sec:mmp}

A crack and the border of a shadow, a joint, or a painted marking all produce
strong gradients. What distinguishes them is the symmetry of the
cross-section: across a crack the intensity profile is an even, dark valley,
whereas across a shadow border it is an odd step. The monogenic
signal~\cite{felsberg_monogenic} measures this symmetry in every direction at
once.

\noindent\textbf{Monogenic responses.}
The MMP works on the half-resolution log-luminance $J_2=\avg{2}J$. At three
scales $s\in\{1,2,3\}$, it applies an isotropic log-Gabor
band-pass filter~\cite{field_loggabor} $g_s$ with $\hat g_s(0)=0$, and pairs it
with the Riesz transform $\mathcal{R}$, the vector-valued filter with transfer
function $-i\,\nu/\norm{\nu}_2$. Each scale yields an even response and a
two-component odd response,
\begin{equation}
e_s=g_s\star J_2,\qquad
o_s=\mathcal{R}e_s\in\R^2,
\label{eq:mono}
\end{equation}
which form the monogenic signal $F_s=(e_s,o_s)$ with local amplitude
$A_s=\abs{F_s}_\epsilon$. All filtering is done with fast Fourier transforms.

\noindent\textbf{Monogenic descriptors.}
Besides the even response, the odd magnitude, and the compressed amplitude of
each scale, the MMP computes three dimensionless ratios: the parity $\chi_s$,
the phase congruency~\cite{kovesi_pc} $\mathrm{PC}$, and the dark-line index
$D$,
\begin{align}
\chi_s &= \frac{e_s^2-\norm{o_s}_2^2}{e_s^2+\norm{o_s}_2^2+\epsilon_\chi},
\label{eq:parity}\\[2pt]
\mathrm{PC} &= \frac{\big\lvert\sum_{s} F_s\big\rvert_{\epsilon}}{\sum_{s} A_s+\epsilon_1},
\label{eq:pc}\\[2pt]
D &= \frac{1}{3}\sum_{s} \frac{(-e_s)_+-\abs{o_s}_\epsilon}{A_s+\epsilon_1},
\label{eq:dark}
\end{align}
with small stabilizing constants and $(t)_+=\max(t,0)$. Up to
$\epsilon_\chi$, the parity is the cosine of twice the local phase, so it is
$+1$ on symmetric lines and $-1$ on antisymmetric edges. All descriptors are
averaged onto the quarter grid, giving the $14$ channels of $\Xmono$.

\begin{proposition}[Line-versus-edge separation]
\label{prop:parity}
Let $J_2(p)=h(\ip{p-p_0}{n})$ for a unit vector $n$ and a bounded profile $h$,
and consider the limit of vanishing stabilizers.
\textup{(i)} If $h$ is even and $e_s(p_0)\neq0$, then $o_s(p_0)=0$ and
$\chi_s(p_0)=+1$, and $D_s(p_0)=+1$ on a dark line $(e_s(p_0)<0)$ and
$D_s(p_0)=0$ on a bright line.
\textup{(ii)} If $h-h(0)$ is odd and $o_s(p_0)\neq0$, then $e_s(p_0)=0$ and
$\chi_s(p_0)=D_s(p_0)=-1$.
\textup{(iii)} Wherever $\sum_sA_s>0$, $0\le\mathrm{PC}\le1$, with
$\mathrm{PC}=1$ if and only if the $F_s$ are non-negative multiples of one
vector.
None of these values depends on $n$, and $\chi_s$, $\mathrm{PC}$, and $D$ are
invariant under $J\mapsto\lambda J+\mu$ with $\lambda>0$.
\end{proposition}

\noindent
The centerline of a dark crack and the border of a shadow therefore map to
opposite extremes of both the parity and the dark-line index, whatever their
contrast or orientation; on synthetic lines and steps the implementation
returns $\chi_s=\pm1.000$ and $D=+0.997$ and $-0.998$ (\cref{fig:lineedge}).
The MMP states \emph{what kind} of profile is present at each pixel. It does
not keep the orientation, which is the job of the scattering path.

\subsection{Orientation-Conditioned Scattering}
\label{sec:ocs}

Along the tangent of a crack, the wavelet modulus persists over many pixels;
across its normal it forms a narrow ridge. A two-layer scattering
network~\cite{mallat_scattering,bruna_scattering} pairs every first-order
orientation with every second-order orientation, so the number of paths grows
as $L^2$, and most pairs have no geometric meaning for a curvilinear
structure. OCS keeps two directions per branch and analyzes each first-order
envelope only \emph{along} its tangent and \emph{across} its normal
(\cref{fig:arch}).

\noindent\textbf{First-order envelopes.}
For $L=4$ orientations $\theta_k=k\pi/4$ with normal $n_k$ and tangent
$\tau_k$, and two scales $j\in\{1,2\}$, OCS uses complex Morlet wavelets
$\psi_{j,k}$ that oscillate along $n_k$, have zero mean, and have unit
$\ell_1$ norm. Applying the eight wavelets to $J$, taking the modulus, and
averaging onto the quarter grid gives eight envelope maps
\begin{equation}
U_b=\abs{J\star\psi_{j,k}}_{\epsilon},\qquad u_b=\avg{4}U_b,
\label{eq:u1}
\end{equation}
indexed by the branch $b=(j,k)$. A thin structure whose normal is close to
$n_k$ excites branch $b$ strongly, and $\tau_k$ is then its tangent.

\noindent\textbf{Conditioned second-order filtering.}
For a unit direction $d$, let $\phi_d$ be a non-negative, unit-mass,
anisotropic Gaussian low-pass filter elongated along $d$, and let $\psi_d$ be a
zero-mean band-pass wavelet obtained by modulating $\phi_d$ along $d$. Each
envelope is filtered in its own frame $(\tau_k,n_k)$:
\begin{equation}
\begin{aligned}
m_b^{\tpar}&=u_b\star\phi_{\tau_k}, & m_b^{\perp}&=u_b\star\phi_{n_k},\\
s_b^{\tpar}&=\abs{u_b\star\psi_{\tau_k}}_{\epsilon}, & s_b^{\perp}&=\abs{u_b\star\psi_{n_k}}_{\epsilon}.
\end{aligned}
\label{eq:ocs}
\end{equation}
The $m$ terms average the envelope and the $s$ terms are second-order
scattering moduli, along and across the candidate structure. Because the
second-order direction is tied to the first, OCS needs $2L$ second-order
wavelets per scale instead of $L^2$, and it averages nothing beyond the
quarter grid, so the localization of thin structures is kept.

\noindent\textbf{Normalization.}
The four maps of each branch are divided by a floored root-mean-square of the
branch envelope over the image and clipped, which makes them invariant to
global contrast while keeping their ratios. The eight branches give the $32$
channels of $\Xocs$.

\begin{proposition}[Directional selectivity]
\label{prop:direction}
Let $u\in C^1(\R^2)\cap L^\infty(\R^2)$ and let $\phi_d$, $\psi_d$ be the
continuous versions of the second-order filters. Then for all $p$,
\begin{equation}
\abs{(u\star\psi_d)(p)}\le M_d\,\norm{\partial_d u}_\infty,
\quad M_d=\!\int\!\abs{\ip{q}{d}}\,\abs{\psi_d(q)}\,\mathrm{d}q,
\label{eq:dirbound}
\end{equation}
so $u\star\psi_d\equiv0$ whenever $u$ is invariant along $d$, whatever its
profile across $d$. If in addition $u(p)=\bar u(\ip{p-p_0}{d^\perp})$ with
$\bar u$ even and non-increasing in $\abs{\cdot}$, then
$(u\star\phi_d)(p_0)\ge(u\star\phi_{d^\perp})(p_0)$.
\end{proposition}

\noindent
On a straight crack segment, the envelope is a ridge that does not change
along $\tau_k$, so $s_b^{\tpar}=0$ and $m_b^{\tpar}\ge m_b^{\perp}$, while
$s_b^{\perp}$ carries the cross-section. By \cref{eq:dirbound}, $s_b^{\tpar}$
can only rise where the envelope changes along the tangent: at crack ends,
junctions, and sharp bends. Isotropic texture excites $s_b^{\tpar}$ and
$s_b^{\perp}$ alike (\cref{fig:alongacross}).

\begin{proposition}[Non-expansive stability and contrast invariance]
\label{prop:stable}
Let $\Phi(J)=(m_b^{\tpar},m_b^{\perp},s_b^{\tpar},s_b^{\perp})_{b}$ be the
OCS cascade before normalization.
\textup{(i)} $\norm{\Phi(J)-\Phi(J')}_\infty\le\norm{J-J'}_\infty$ for all
$J,J'$.
\textup{(ii)} In the limit $\epsilon\to0$,
$\Phi(\lambda J+\mu)=\lambda\,\Phi(J)$ for all $\lambda>0$, $\mu\in\R$.
Consequently, when the normalization floor and the clipping are inactive,
$\Xocs$ is invariant under joint exposure and gamma changes
$\ell\mapsto a\,\ell^{\lambda}$.
\end{proposition}

\noindent
A multiplicative perturbation of the image is therefore never amplified by the
cascade. Both computed paths also commute with flips and quarter turns, up to
a fixed permutation of the OCS branches.

\subsection{Pixel path and learned trunk}
\label{sec:trunk}

\noindent\textbf{Lossless pixel path.}
The computed paths discard color and absolute brightness by design. To keep
the complete input without running learned convolutions at full resolution,
a pixel-unshuffle~\cite{pixelshuffle} of stride $4$ packs the $16$ RGB pixels
of each $4\times4$ cell into $48$ channels on $\Omega_4$. The map is a
bijection, so the trunk sees every input value.

\noindent\textbf{Trunk.}
All spatial mixing uses one building block: a depthwise
$3\times3$ convolution, a $1\times1$ convolution, group
normalization~\cite{groupnorm}, a SiLU activation~\cite{silu}, and a damped
residual connection. A pointwise stem fuses the $94$ input channels into width
$c$, two blocks refine the features on $\Omega_4$, and two more blocks of width
$2c$ operate on $\Omega_8$.

\noindent\textbf{Context pyramid and head.}
Telling a crack from a joint, a stain, or a shadow needs context from a larger
neighborhood. A small pyramid applies one block on
$\Omega_{16}$ and one on $\Omega_{32}$. Trunk and context features are
upsampled to the quarter grid, concatenated, fused to width $c$, and projected
to $16$ sub-pixel logits per cell, which an inverse pixel-unshuffle arranges
into the full-resolution logit map. No learned layer runs at full or half
resolution. The trunk uses group normalization rather than batch
normalization, so no running statistics are estimated on the training set.

\subsection{Complexity}
\label{sec:complexity}

The model has $15{,}280$ learnable parameters at $c=24$ ($61\,\mathrm{kB}$ in
$32$-bit precision), $46{,}912$ at $c=48$, and $162{,}016$ at $c=96$. Of the
$15{,}280$, only $1{,}584$ are in spatial filters; all others perform $1\times1$
channel mixing or normalization. The computed paths have no parameters and
little cost: one bank of small wavelets runs at full resolution on a single
channel, the MMP runs at half resolution in the Fourier domain, and everything
else runs on $\Omega_4$ or coarser. At $512\times512$, CondScat-24 requires
$0.45$\,GFLOPs and CondScat-96 $1.73$\,GFLOPs.

\subsection{Training objective}
\label{sec:loss}

CondScat is trained end to end with the sum of pixel-wise binary
cross-entropy and soft Dice loss, without auxiliary heads, deep supervision,
or boundary weighting.

\section{Experiments}
\label{sec:experiments}

\subsection{Setup}
\label{sec:setup}

\noindent\textbf{Two protocols.}
We evaluate CondScat under two protocols that are never mixed within a table.
For comparison with published methods we use the four-dataset benchmark and
evaluation script released with MixerCSeg~\cite{mixercseg}: DeepCrack
(368 / 53 / 106 training, validation, and test images)~\cite{deepcrack_liu},
CamCrack789 (553 / 79 / 157)~\cite{camcrack789}, CrackMap
(84 / 12 / 24)~\cite{crackmap}, and Crack500
(2{,}357 / 336 / 675)~\cite{crack500}. Images are resized to $512\times512$,
models are trained for 50 epochs, and, following the benchmark, the epoch with
the highest test mIoU is reported for every method. Because this rule selects
on the test set, we also report our runs with the epoch selected on the
validation images (\cref{tab:valrule}).

For controlled multi-seed ablations and for retraining the official code of
competitors, we built a photograph-disjoint split of CRACK500. The Crack500
crops are cut from full photographs, and the distributed split places crops of
the same photograph in training and test. Grouping the $3{,}368$ crops by source
photograph gives $2{,}340$ training, $535$ validation, and $493$ reserved test
crops at $384\times544$. Checkpoints and thresholds are selected on the
validation crops, on which the scores of this split are reported.

\noindent\textbf{Training and metrics.}
Every CondScat model is trained from scratch, without pretraining or external
data, with AdamW~\cite{adamw}, a cosine schedule, the loss of
\cref{sec:loss}, and random flips. On the benchmark we use three random seeds
and the four official metrics: mIoU, ODS, OIS, and F1 at a fixed threshold. On
the photograph-disjoint split all models, including the official
implementations of MixerCSeg and SCSegamba, are trained for 40 epochs in one
loop, and we report mean per-image F1 (mF1) and pooled pixel-level F1. Latency
is measured on single $384\times544$ images on an NVIDIA A100 GPU.

\subsection{Comparison on the public benchmark}
\label{sec:sota}

\begin{table*}[t]
\centering
\caption{Comparison with published state-of-the-art methods on the four
datasets of the public benchmark~\cite{mixercseg} at $512\times512$
resolution (baseline scores from the benchmark; CondScat: mean over three
seeds, standard deviations at most $0.0031$). Best results are in \best{bold}
and second-best results are \second{underlined}.}
\label{tab:benchmark}
\setlength{\tabcolsep}{3.2pt}
\resizebox{\textwidth}{!}{%
\begin{tabular}{@{}lrr cccc cccc cccc cccc@{}}
\toprule
 & & & \multicolumn{4}{c}{DeepCrack} & \multicolumn{4}{c}{CamCrack789} & \multicolumn{4}{c}{CrackMap} & \multicolumn{4}{c}{Crack500}\\
\cmidrule(lr){4-7}\cmidrule(lr){8-11}\cmidrule(lr){12-15}\cmidrule(l){16-19}
Method & Params & GFLOPs & mIoU & ODS & OIS & F1 & mIoU & ODS & OIS & F1 & mIoU & ODS & OIS & F1 & mIoU & ODS & OIS & F1\\
\midrule
U-Net~\cite{unet} & 28.99M & 204.4 & .8987 & .8868 & .8940 & .8999 & .8372 & .7991 & .8066 & .7353 & .7983 & .7540 & .7865 & .7363 & .7105 & .6238 & .6610 & .5410\\
CarNet~\cite{carnet} & 4.89M & 19.0 & .8875 & .8688 & .8702 & .8939 & .8257 & .7830 & .7853 & .7251 & .7568 & .6840 & .7117 & .6400 & .6428 & .5487 & .5921 & .3636\\
RINDNet~\cite{rindnet} & 59.39M & 695.8 & .8391 & .8087 & .8267 & .8377 & .8137 & .7628 & .7728 & .6050 & .7425 & .6745 & .6943 & .6699 & .7381 & .6469 & .6483 & .7119\\
DTrCNet~\cite{dtrcnet} & 63.83M & 122.6 & .8661 & .8473 & .8512 & .8566 & .8150 & .7719 & .7749 & .7836 & .7812 & .7328 & .7413 & .7276 & .7627 & .7012 & .7241 & .7357\\
SCSegamba~\cite{scsegamba} & 2.80M & 18.2 & .9022 & .8938 & .8990 & .9110 & .8268 & .7919 & .7939 & .7876 & .8094 & .7741 & .7766 & .7678 & .7778 & .7244 & .7370 & .7553\\
RestorMixer~\cite{restormixer} & 3.19M & 98.7 & .9008 & .8889 & .8957 & .9051 & .8356 & .7965 & .8018 & .7392 & .7887 & .7414 & .7844 & .6631 & .7425 & .6637 & .6821 & .6962\\
MambaVision~\cite{mambavision} & 13.57M & 642.9 & .8991 & .8851 & .9047 & .8799 & .8146 & .7603 & .7626 & .7076 & .7737 & .7162 & .7657 & .6862 & .7015 & .6304 & .6480 & .4603\\
MixerCSeg~\cite{mixercseg} & 2.54M & 2.05 & .9151 & .9094 & .9197 & .9205 & .8409 & .8115 & .8202 & .8244 & .8123 & .7781 & .7806 & .7817 & .7824 & .7281 & .7483 & .7755\\
\midrule
CondScat-24 (ours) & \best{15.3K} & \best{0.45} & \second{.9218} & \second{.9174} & \second{.9254} & \second{.9259} & \second{.8555} & \second{.8321} & \second{.8433} & \second{.8452} & \second{.8235} & \second{.7943} & \second{.8013} & \second{.7956} & \second{.7927} & \second{.7447} & \second{.7600} & \second{.7867}\\
CondScat-96 (ours) & \second{162K} & \second{1.73} & \best{.9258} & \best{.9219} & \best{.9311} & \best{.9304} & \best{.8685} & \best{.8495} & \best{.8600} & \best{.8623} & \best{.8345} & \best{.8094} & \best{.8179} & \best{.8096} & \best{.7980} & \best{.7525} & \best{.7662} & \best{.7937}\\
\bottomrule
\end{tabular}}
\end{table*}

\begin{figure}[t]
\centering
\includegraphics[width=0.95\linewidth]{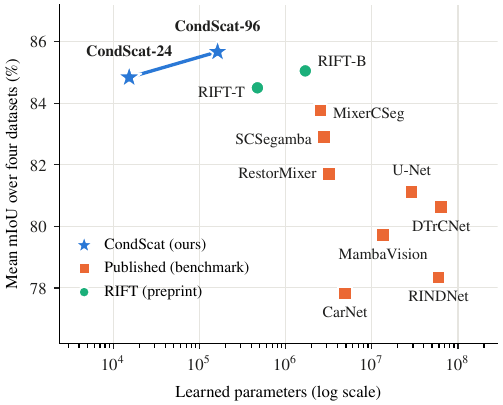}
\caption{Mean mIoU over the four benchmark datasets against the number of
learned parameters (log scale): published rows of the benchmark
table~\cite{mixercseg}, the RIFT preprint~\cite{rift} as reported by its
authors, and CondScat (means of three seeds).}
\label{fig:tradeoff}
\end{figure}

\cref{tab:benchmark} compares CondScat with eight CNN, Transformer, Mamba,
and hybrid architectures. With $15{,}280$ parameters and $0.45$\,GFLOPs,
CondScat-24 outperforms all eight published methods in all 16 columns.
Compared with the strongest prior method, MixerCSeg, it improves mIoU by
$0.67$ to $1.46$ points and F1 by $0.54$ to $2.08$ points on the four
datasets, with $166\times$ fewer parameters and $4.6\times$ fewer GFLOPs.
Averaged over the datasets, the margins are $1.07$ points of mIoU, $1.54$ of
ODS, $1.53$ of OIS, and $1.28$ of F1. Compared with SCSegamba, CondScat-24
raises the mean mIoU from $82.91\%$ to $84.84\%$ with $183\times$ fewer
parameters and $40\times$ fewer GFLOPs. CondScat-96 ($162$K parameters) is
best in all 16 columns, with a mean mIoU of $85.67\%$; it exceeds MixerCSeg by
$1.07$ to $2.76$ points of mIoU with $16\times$ fewer parameters, and by
$2.76$ points of mIoU and $3.79$ points of F1 on CamCrack789.
\cref{fig:tradeoff} places these results against model size.

\noindent\textbf{Stability and stricter selection.}
The standard deviation over seeds is at most $0.0031$ for every score, and
each of the $24$ individual runs scores above the best published method on all
four metrics of its dataset. With the epoch selected on validation images
(\cref{tab:valrule}), scores change by at most $0.018$. CondScat-96 stays
above all published methods in all 16 columns for every seed, and CondScat-24
in 15 of 16; in the F1 column of CrackMap, a dataset with 12 validation
images, its mean is $0.0044$ below MixerCSeg.

\begin{table*}[t]
\centering
\caption{CondScat with the epoch selected on the validation images (means of
three seeds). ``Seeds'': number of seeds above the published MixerCSeg row on
all four metrics.}
\label{tab:valrule}
\setlength{\tabcolsep}{2.4pt}
\scriptsize
\begin{tabular}{@{}l ccccc ccccc ccccc ccccc@{}}
\toprule
 & \multicolumn{5}{c}{DeepCrack} & \multicolumn{5}{c}{CamCrack789} & \multicolumn{5}{c}{CrackMap} & \multicolumn{5}{c}{Crack500}\\
\cmidrule(lr){2-6}\cmidrule(lr){7-11}\cmidrule(lr){12-16}\cmidrule(l){17-21}
Method & mIoU & ODS & OIS & F1 & Seeds & mIoU & ODS & OIS & F1 & Seeds & mIoU & ODS & OIS & F1 & Seeds & mIoU & ODS & OIS & F1 & Seeds\\
\midrule
MixerCSeg~\cite{mixercseg} & .9151 & .9094 & .9197 & .9205 & & .8409 & .8115 & .8202 & .8244 & & .8123 & .7781 & .7806 & .7817 & & .7824 & .7281 & .7483 & .7755 & \\
CondScat-24 & .9187 & .9136 & .9226 & .9240 & 2/3 & .8551 & .8315 & .8430 & .8450 & 3/3 & .8180 & .7866 & .7977 & .7773 & 1/3 & .7926 & .7447 & .7609 & .7868 & 3/3\\
CondScat-96 & \best{.9234} & \best{.9190} & \best{.9283} & \best{.9284} & 3/3 & \best{.8682} & \best{.8492} & \best{.8599} & \best{.8619} & 3/3 & \best{.8301} & \best{.8033} & \best{.8149} & \best{.7947} & 3/3 & \best{.7979} & \best{.7524} & \best{.7661} & \best{.7932} & 3/3\\
\bottomrule
\end{tabular}
\end{table*}

\subsection{Controlled retraining and efficiency}
\label{sec:efficiency}

\begin{table}[t]
\centering
\caption{Results on the photograph-disjoint CRACK500 split. Top: controlled
retraining in one loop with identical loss (three seeds for CondScat, single
runs otherwise). Bottom: ablation at width $c=24$ (five seeds; three for the
full model).}
\label{tab:own_harness}\label{tab:ablation}
\setlength{\tabcolsep}{4pt}
\footnotesize
\begin{tabular}{@{}lrcc@{}}
\toprule
Method or configuration & Params & mF1 (\%) & F1 (\%)\\
\midrule
SegFormer-B0~\cite{Xie2021} & 3.71M & 71.14 & 75.56\\
SCSegamba~\cite{scsegamba} & 3.05M & \second{71.75} & 76.32\\
MixerCSeg~\cite{mixercseg} & 2.51M & 71.07 & 75.72\\
CondScat-24 & \best{15.3K} & 71.11$\pm$0.15 & 76.26\\
CondScat-48 & \second{46.9K} & 71.70$\pm$0.18 & 76.74\\
CondScat-96 & 162K & \best{72.02$\pm$0.21} & \best{76.99}\\
CondScat-192 & 600K & 71.71 & \second{76.80}\\
\midrule
Pixel path only ($\Xpix$) & 14{,}176 & 70.36$\pm$0.05 & 75.52\\
Pixel + MMP, no context pyramid & 12{,}448 & 69.17$\pm$0.18 & 74.51\\
Pixel + MMP ($\Xpix,\Xmono$) & 14{,}512 & 70.81$\pm$0.15 & 75.92\\
Pixel + 1st-order scattering & 14{,}800 & 70.53$\pm$0.16 & 75.65\\
Pixel + uncond.\ 2nd-order scattering & 15{,}184 & 70.59$\pm$0.18 & 75.70\\
Pixel + MMP + OCS (\best{CondScat-24}) & 15{,}280 & \best{71.11$\pm$0.15} & \best{76.26}\\
\bottomrule
\end{tabular}
\end{table}

The benchmark rows of other methods are published numbers. To separate the
architecture from differences in training recipes, we retrained the official
releases of MixerCSeg and SCSegamba, together with SegFormer-B0, from scratch
in our own loop on the photograph-disjoint split (\cref{tab:own_harness},
top). Under identical loss, augmentation, and checkpoint selection,
CondScat-24 matches all three with $164\times$ to $243\times$ fewer
parameters. A paired bootstrap over the validation images (three-seed
ensemble of CondScat against the single competitor run) shows no significant
difference in mF1 to MixerCSeg ($+0.47$ points, $95\%$ interval
$[-0.25,+1.12]$) or SCSegamba ($-0.21$, $[-0.98,+0.50]$). CondScat-96 is the
most accurate of all retrained models and significantly ahead of MixerCSeg
($+1.15$, $[+0.12,+2.17]$), and width $192$ adds nothing. We discuss the
difference between the two protocols in \cref{sec:limitations}.

CondScat-24 has $61$\,kB of weights and processes a $384\times544$ image in
$4.1$\,ms ($245$ images per second). The runtime is dominated by the fixed
full-resolution wavelets and the half-resolution FFTs, so quadrupling the
trunk width to $c=96$ adds only $0.3$\,ms. The complete 50-epoch benchmark
training on Crack500 takes about 3 minutes for CondScat-24 and 4 minutes for
CondScat-96 on a single A100 GPU.

\subsection{Ablation and pathway analysis}
\label{sec:ablation}

The lower part of \cref{tab:ablation} isolates each component at $c=24$.

\noindent\textbf{Regional context.}
Adding the two-scale pyramid to the pixel and monogenic paths gives the
largest single gain, $1.64$ points of mF1 (five of five seeds, interval
$[+1.10,+2.23]$), for about 2K parameters: regional context decides whether a
local dark line belongs to a crack or to background structure.

\noindent\textbf{Monogenic Measurement Path.}
Adding the $14$ weight-free channels of $\Xmono$ to the pixel path improves
mF1 by $0.45$ points on all five seeds (interval $[+0.06,+0.84]$) and removes
$4.8\%$ of the false-alarm pixels at $85\%$ recall, whereas a pixel-only model
widened to the same parameter count stays at $70.36\%$.

\noindent\textbf{Orientation-Conditioned Scattering.}
First-order Morlet moduli or unconditioned second-order scattering in place
of $\Xmono$ gain only $0.17$ and $0.23$ points over the pixel path. Added to
the pixel and monogenic paths, OCS gives the full CondScat-24, the most
accurate variant. The value of conditioning is clearest on a controlled
synthetic study (\cref{tab:auroc}): on $600$ patches of cracks, shadow
borders, wide seams, and texture under illumination and noise changes, the
along-versus-across measurements raise the AUROC of a linear classifier from
$0.916$ to $0.994$, and from $0.902$ to $0.980$ when X- and T-junctions are
added to the positive class. The scores of the hardest negatives fall (wide
seam $0.59\to0.41$, texture $0.19\to0.13$). A nonlinear classifier separates
the classes from the monogenic features alone; the conditioned measurements
make this information \emph{linearly} accessible, which is what a trunk built
from $1\times1$ mixing needs.

\begin{table}[t]
\centering
\caption{Crack against shadow border, seam, and texture on $600$ synthetic
patches (five-fold cross-validated AUROC). Feature counts in parentheses.}
\label{tab:auroc}
\setlength{\tabcolsep}{3.5pt}
\small
\begin{tabular}{@{}lccc@{}}
\toprule
 & \multicolumn{2}{c}{Cracks} & + junctions\\
\cmidrule(lr){2-3}\cmidrule(l){4-4}
Features & linear & nonlinear & linear\\
\midrule
Monogenic (6) & 0.916 & 1.000 & 0.902\\
+ second-order Riesz (10) & 0.917 & 1.000 & 0.925\\
+ along versus across (10) & \best{0.994} & 0.997 & \best{0.980}\\
\bottomrule
\end{tabular}
\end{table}

\noindent\textbf{Alternatives that did not enter the model.}
At the same budget we also tried a learned graph on the monogenic features
($0.34$ points below the plain monogenic model and $4.4\times$ slower), a
competition stage after second-order scattering ($-0.07$ points on average),
the second-order Riesz tensor (redundant with the MMP), learned brightness
gates (they stayed at the identity), and a wider trunk ($71.71\%$ at $c=192$
against $72.02\%$ at $c=96$).

\subsection{Qualitative results}
\label{sec:qualitative}

\begin{figure*}[t]
\centering
\includegraphics[width=0.95\textwidth]{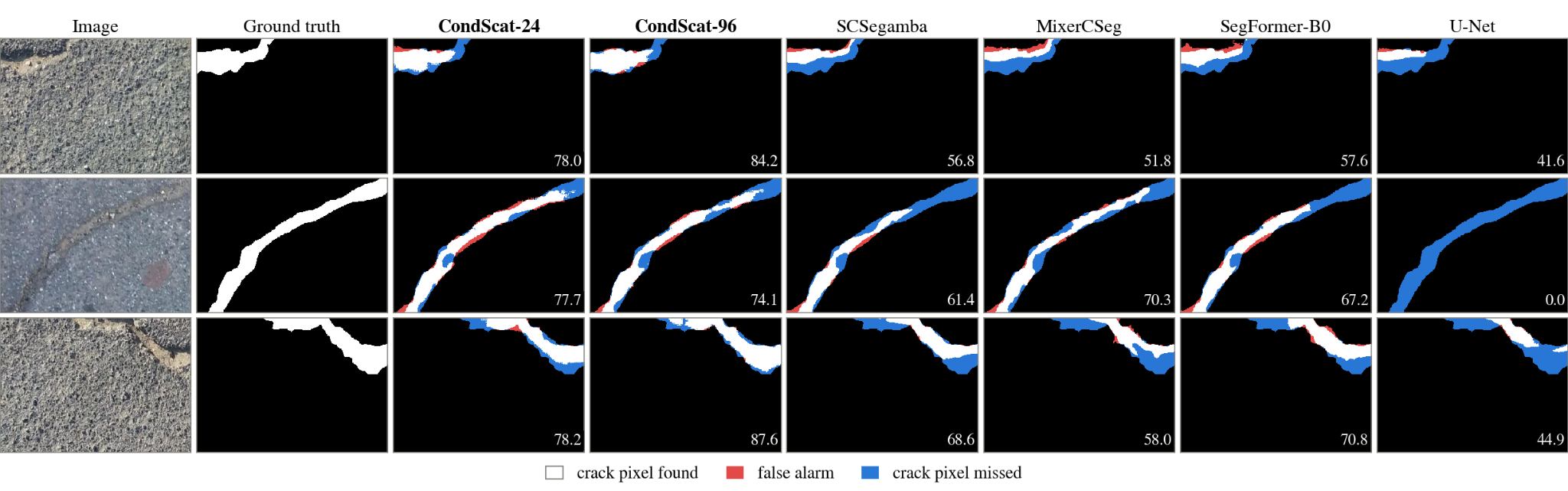}
\caption{Test crops of the photograph-disjoint CRACK500 split for the models
of \cref{tab:own_harness} and a U-Net (31.0M parameters) trained in the same
loop, with the per-image F1 (\%) in each panel. White: crack pixels found;
red: false alarms; blue: missed crack pixels.}
\label{fig:qualitative}
\end{figure*}

\begin{figure*}[t]
\centering
\includegraphics[width=\textwidth]{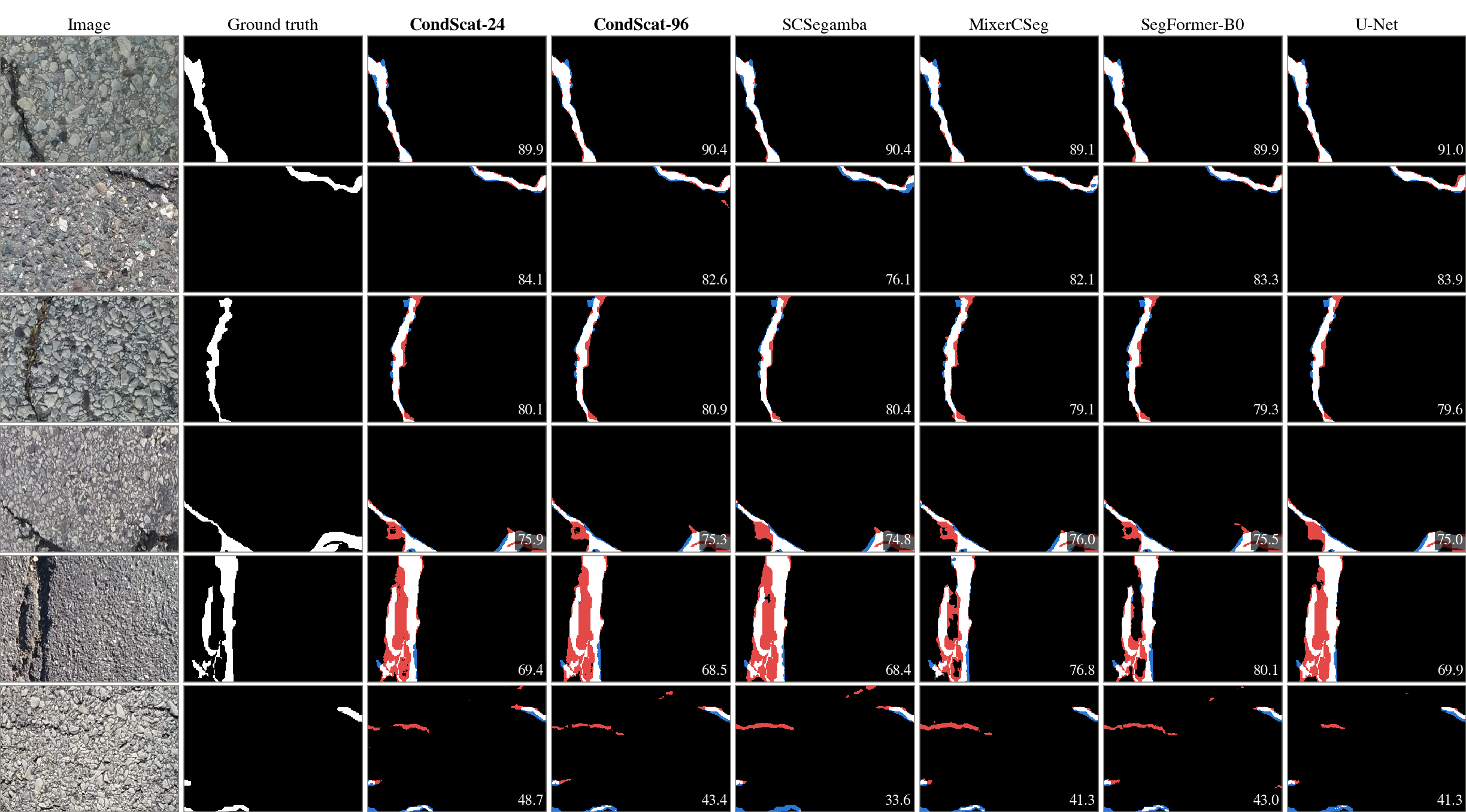}
\caption{Six further test crops of the photograph-disjoint CRACK500 split, for
the models of \cref{fig:qualitative}, ordered from clearly visible to
difficult cracks. Colors and per-image F1 as in \cref{fig:qualitative}.}
\label{fig:qual_more}
\end{figure*}

On the crops of \cref{fig:qualitative}, the larger models miss long parts of
the crack (blue), whereas CondScat-24 and CondScat-96 recover most of it with
$15$ to $2{,}000$ times fewer parameters. \cref{fig:qual_more} shows six
further crops. On clearly visible cracks (rows 1 and 3) all models are within
two points of F1. On the thin crack of row 2, CondScat-24 has the highest F1
($84.1\%$). Rows 4 to 6 are difficult crops with wide, irregular, or faint
cracks next to joints and coarse aggregate, where every model produces false
alarms; on the faintest one (row 6), CondScat-24 again has the highest F1
($48.7\%$, against $33.6\%$ to $43.4\%$ for the other models). Row 5 shows the
opposite case: SegFormer-B0 ($80.1\%$) and MixerCSeg ($76.8\%$) are clearly
better than CondScat-24 and CondScat-96 ($69.4\%$ and $68.5\%$).

\subsection{Cast shadows}
\label{sec:shadows}

\begin{figure*}[t]
\centering
\includegraphics[width=\textwidth]{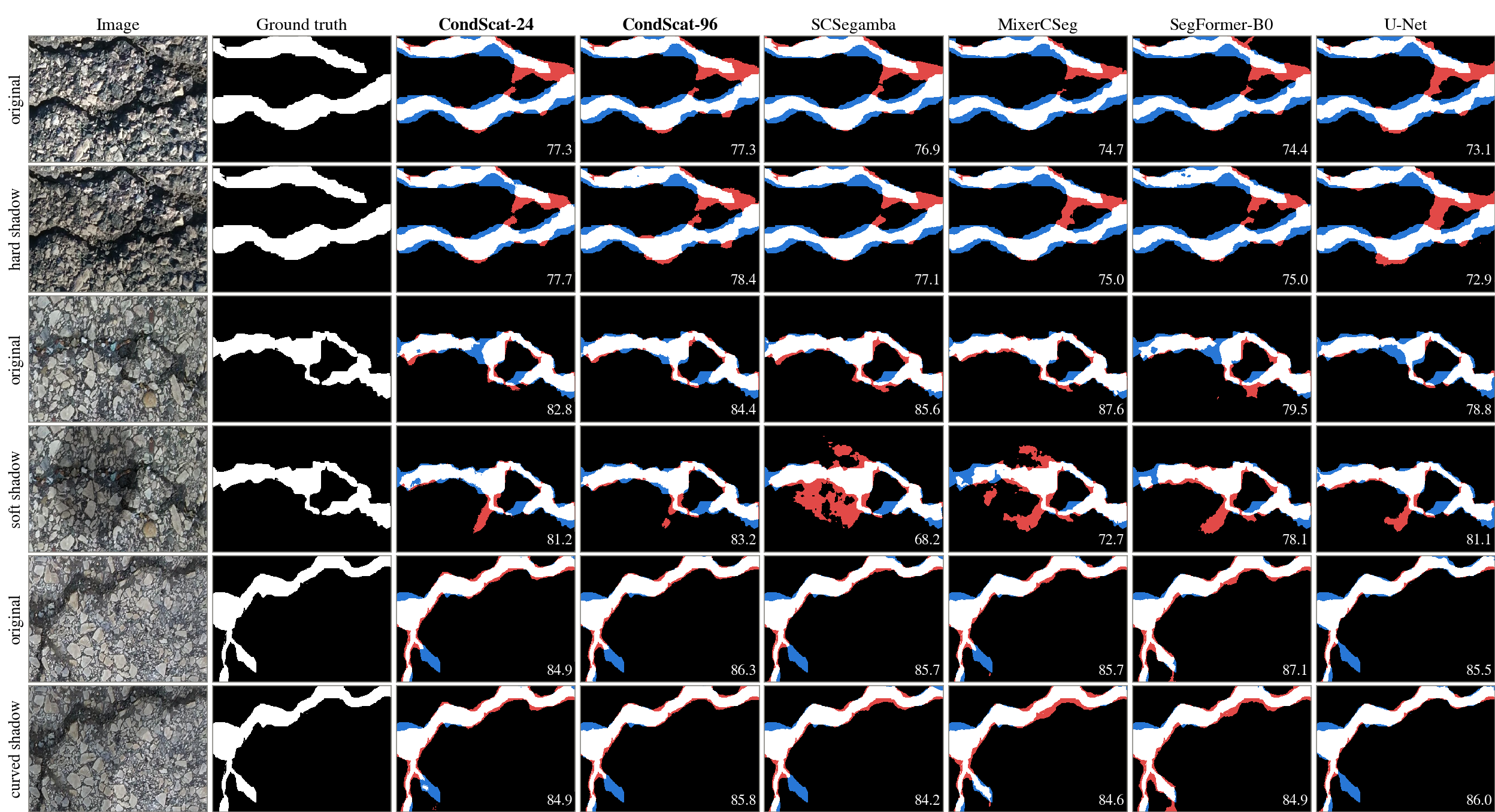}
\caption{Synthetic cast shadows on three test crops of the photograph-disjoint
CRACK500 split. Each pair of rows shows a crop without and with a hard, soft,
or curved shadow, and the predictions of all models (colors and per-image F1
as in \cref{fig:qualitative}).}
\label{fig:shadow_models}
\end{figure*}

\cref{prop:exposure,prop:parity} describe the $46$ computed channels: they are
invariant to exposure, a soft penumbra perturbs them only through its
gradient, and a shadow border has the opposite parity and dark-line sign of a
crack. The trained network also reads the raw pixels, which carry the
absolute darkness that a shadow imitates.

\noindent\textbf{Examples across models.}
\cref{fig:shadow_models} adds a hard, a soft, and a curved shadow to three
crops. Under the hard and the curved shadow, the F1 of every model changes by
at most $2.2$ points. Under the soft shadow, SCSegamba and MixerCSeg mark part
of the shadowed area as crack and lose $17.4$ and $14.9$ points of F1, whereas
CondScat-24 and CondScat-96 change by $1.6$ and $1.2$ points. These are three
examples; the measurements below quantify the behavior of CondScat.

\noindent\textbf{Which input carries the shadow.}
In short continuations of a trained CondScat-24, removing the pixel path cuts
the false alarms on a validation crop with a natural cast shadow by $68\%$ and
raises its F1 by $23.5$ points, while the mean mF1 falls from $71.14\%$ to
$67.40\%$: the computed paths alone separate the crack from the shadow, as the
propositions predict, and absolute intensity is useful for overall accuracy
but is also the cue a shadow imitates.

\noindent\textbf{An explicit input route.}
Because the pixel path is a separate, lossless input, it can be replaced
without touching the rest of the network (\cref{tab:routes}).
Log-chromaticity~\cite{finlayson2006} removes $67\%$ of the false alarms
created by synthetic soft, hard, and curved shadows, consistently for the
three kinds, at $2.6$ points of mF1, because a grey crack on grey pavement has
no chromatic contrast. Training with synthetic shadows halves the
shadow-induced false alarms ($-48.8\%$) at unchanged accuracy. The design thus
offers a choice that a learned backbone does not: keep RGB for the best
benchmark accuracy, or switch the input route for deployments dominated by
cast shadows, with a known cost.

\begin{table}[t]
\centering
\caption{Replacing the pixel path (five continuation seeds). New FP:
false-alarm pixels created by synthetic soft, hard, and curved shadows,
summed.}
\label{tab:routes}
\setlength{\tabcolsep}{3pt}
\footnotesize
\begin{tabular}{@{}lcccc@{}}
\toprule
Route replacing $\Xpix$ & mF1 (\%) & F1 (\%) & New FP & $\Delta$\\
\midrule
RGB (CondScat) & \best{$71.13\pm0.06$} & \best{76.51} & 229{,}459 & ---\\
Detail only (no cell mean) & $67.98\pm0.06$ & 73.74 & 193{,}871 & $-15.5\%$\\
Log-chromaticity & $68.53\pm0.10$ & 74.26 & \best{75{,}403} & \best{$-67.1\%$}\\
RGB + global gates & $71.13\pm0.06$ & 76.51 & 229{,}379 & $-0.0\%$\\
RGB + spatial gates & $71.13\pm0.06$ & 76.51 & 229{,}384 & $-0.0\%$\\
\bottomrule
\end{tabular}
\end{table}

\subsection{Pretraining and transfer}
\label{sec:transfer}

All results above use no external data, which is the setting in which the
efficiency of an architecture can be measured. Here we relate CondScat to
models with ImageNet pretraining.

\noindent\textbf{From scratch and pretrained.}
On the photograph-disjoint split, a U-Net with a MiT-B0 encoder reaches
$70.65\%$ mF1 from scratch, below CondScat-24 ($71.11\%$) with $363$ times
more parameters. With ImageNet pretraining and its best learning rate it
reaches $73.21\%$ over three seeds. ImageNet pretraining is therefore worth
about $2.6$ points for this model, a gain that is complementary to the
design of the network.

\noindent\textbf{Pretraining on crack data.}
A $15$K-parameter model can itself be pretrained on another crack dataset in
minutes. On our own splits of DeepCrack and CrackMap (two seeds each),
initializing CondScat-24 from its CRACK500 weights improves mean-image F1 by
$0.9$ and $2.8$ points on average. On CrackMap, the crack-pretrained
CondScat-24 ($74.5\%$) is above the ImageNet-pretrained MiT-B0 U-Net
($72.5\%$) and within one point of the same Transformer pretrained on both
ImageNet and CRACK500 ($75.3\%$), with $0.28\%$ of its parameters.

\noindent\textbf{Zero-shot transfer.}
Trained on our CRACK500 split and applied without any adaptation (one run
each, pooled F1), CondScat-24 reaches $80.4\%$ on DeepCrack and $73.7\%$ on
CrackMap, the ImageNet-pretrained MiT-B0 U-Net $79.2\%$ and $75.6\%$, and an
ImageNet-pretrained U-Net with a MobileNetV3 encoder ($6.69$M parameters)
$67.8\%$ and $72.3\%$. Trained from scratch on one dataset, the 15K-parameter
model transfers about as well as a pretrained Transformer of $5.55$M
parameters.

\section{Discussion}
\label{sec:discussion}

\subsection{What the results say about the design}

Three observations from \cref{sec:experiments} point in the same direction.
First, accuracy saturates early with trunk width: $46.9$K parameters already
reach $71.70\%$ mF1 on the photograph-disjoint split, $162$K reach $72.02\%$,
and $600$K add nothing (\cref{tab:own_harness}). The limiting factor is not
the capacity of the learned part. Second, the components that compute
geometry give consistent gains over the pixel path at almost no parameter
cost: the MMP on every seed, and OCS on top of it. Third, a model that learns
almost no spatial filters is competitive with, and on the public benchmark
better than, models that learn millions. Together these results support the
claim of \cref{sec:principle}: for a target whose local geometry is known,
computing the geometry is cheaper than learning it, and the saved capacity was
not needed.

The design also changes what can be said about a model. The behavior of
the $46$ computed channels under exposure, contrast, orientation, and small
perturbations is a theorem, not an empirical observation, and it holds on any
image. The learned trunk is still a neural network, so the end-to-end model
has no such guarantee; but the part of the model that sees the spatial
structure of the image does.

\subsection{Beyond cracks}

The computed paths are defined by a few physical quantities: the scales of
the band-pass filters, the polarity of the target, the number of
orientations, and the length over which a structure is assumed straight. None
of them is specific to cracks. \cref{tab:targets} lists thin, oriented
structures in other fields and the changes that the design would need. We
have \emph{not} evaluated CondScat on any of them; the table describes how
the design transfers, not a result.

\begin{table}[t]
\centering
\caption{Thin, oriented structures in other fields and the adaptation of the
computed paths that each would need. Not evaluated in this paper.}
\label{tab:targets}
\setlength{\tabcolsep}{3pt}
\footnotesize
\begin{tabular}{@{}p{0.36\linewidth}p{0.58\linewidth}@{}}
\toprule
Target & Change to the computed paths\\
\midrule
Retinal and angiographic vessels & polarity set by the modality (bright or dark line index); several vessel widths, so more scales\\
\addlinespace
Roads and rivers in aerial images & lower band-pass frequencies for wider structures; color kept by the pixel path\\
\addlinespace
Fibers and filaments in microscopy & bright-line index; finer orientation sampling\\
\addlinespace
Power lines and wires & very thin, long, straight: long along-tangent filters, many orientations\\
\addlinespace
Cell and tissue boundaries & edges rather than lines: the odd response and the step side of the parity\\
\addlinespace
Handwriting and line drawings & strokes of known width; junctions read from the along-tangent coefficients\\
\bottomrule
\end{tabular}
\end{table}

Three adaptations cover most of these cases. \emph{Scale}: the band-pass
frequencies set the widths that the MMP resolves, and wider targets need lower
frequencies; the zero-mean construction keeps
\cref{prop:exposure,prop:stable} valid for any choice. \emph{Polarity}: the
dark-line index uses the negative part of the even response; the positive part
gives a bright-line index with the same proof, and parity and phase
congruency do not depend on polarity at all. \emph{Curvature and orientation
density}: OCS assumes that a structure is locally straight over the support
of its second-order filters, so strongly curved targets need shorter filters,
and finer angular resolution needs more orientations; because OCS uses $2L$
second-order paths instead of $L^2$, the saving grows with $L$.

The front end can also serve as the stem of another network. The
$94$-channel quarter-grid tensor $X$ can replace the first stage of any dense
prediction network that works at stride $4$, adding $46$ provably
exposure-invariant channels and no parameters. More generally, the
measurement-first principle applies whenever a target has local attributes
with known detectors, for example blobs (isotropic band-pass filters at the
right scale), corners and junctions (the along-tangent coefficients of OCS),
or periodic textures (scattering energy at a fixed frequency). Whether this
gives the same efficiency for objects defined mainly by semantics rather than
geometry is an open question that this paper does not answer.

\subsection{Limitations}
\label{sec:limitations}

\noindent\textbf{Protocol of the benchmark.}
The published rows of \cref{tab:benchmark} were not re-run by us, and the
benchmark reports the epoch with the best test mIoU, with three of the four
metrics at their best test threshold. The same rule applies to every row, and
\cref{tab:valrule} removes the epoch selection for our runs, but the
comparison remains one between numbers obtained in different training setups.

\noindent\textbf{Two protocols, two outcomes.}
On the benchmark CondScat-24 is above both state-space models in every
column; under controlled retraining on the photograph-disjoint split it ties
with them. Both statements are measured. The settings differ in schedule,
resolution, split, and who trained the models, and we have not isolated which
difference explains the gap. CondScat-96 is ahead in both settings.

\noindent\textbf{Crop-level splits.}
In the Crack500 split of the benchmark, crops of the same photograph appear in
training and test, for every row of the table. Our photograph-disjoint split
removes this for the controlled comparison.

\noindent\textbf{Scope of the front end.}
The computed paths are designed for thin, dark, elongated structures. Wide
spalling, potholes, or defects without a clear cross-section depend on the
learned trunk and the context pyramid alone, and we have not evaluated them
separately. The model is also trained without external data; with ImageNet
pretraining, a MiT-B0 U-Net is about two points of mF1 above CondScat-24 on
the photograph-disjoint split (\cref{sec:transfer}).

\noindent\textbf{One target.}
All experiments concern cracks. The adaptations of \cref{tab:targets} follow
from the construction, but their accuracy is unknown until they are tested.

\section{Conclusion}
\label{sec:conclusion}

We proposed measurement-first segmentation, in which the spatial analysis of
an image is computed by fixed operators with proved properties and only a
small trunk is learned, and we built CondScat on this principle. A
weight-free Monogenic Measurement Path measures the symmetry and polarity of
cross-sections, and Orientation-Conditioned Scattering measures whether an
oriented structure continues along its tangent. With $15{,}280$ learnable
parameters the model surpasses all eight published methods in all 16 columns
of a four-dataset public benchmark, at $166$ to $4{,}177$ times fewer
parameters, and a $162$K-parameter version is best in every column. It
matches state-space models under controlled retraining, trains in minutes,
and runs in milliseconds. For structures whose local geometry is known,
learning that geometry from data is not necessary. We expect the same design
to apply to other thin, oriented structures, and testing it there is the next
step.

\section*{Acknowledgments and AI disclosure}
Claude (Anthropic) was used to assist with language editing, consistency
checks of notation and reported numbers, and the preparation of figures from
the author's code and results. The method, the code, the experiments, and the
paper are the author's work, and the author takes full responsibility for all
content.

{
    \small
    \bibliographystyle{ieeenat_fullname}
    \bibliography{main}

\begin{thebibliography}{52}
\providecommand{\natexlab}[1]{#1}
\providecommand{\url}[1]{\texttt{#1}}
\expandafter\ifx\csname urlstyle\endcsname\relax
  \providecommand{\doi}[1]{doi: #1}\else
  \providecommand{\doi}{doi: \begingroup \urlstyle{rm}\Url}\fi

\bibitem[Ai et~al.(2023)Ai, Jiang, Lam, He, and Li]{Ai2023}
Dihao Ai, Guiyuan Jiang, Siew-Kei Lam, Peihua He, and Chengwu Li.
\newblock Computer vision framework for crack detection of civil
  infrastructure---a review.
\newblock \emph{Engineering Applications of Artificial Intelligence},
  117:\penalty0 105478, 2023.

\bibitem[Amirkhani et~al.(2024)Amirkhani, Allili, Hebbache, Hammouche, and
  Lapointe]{Amirkhani24}
Dariush Amirkhani, Mohand~Sa{\"\i}d Allili, Loubna Hebbache, Nabil Hammouche,
  and Jean-Fran{\c{c}}ois Lapointe.
\newblock Visual concrete bridge defect classification and detection using deep
  learning: A systematic review.
\newblock \emph{IEEE Transactions on Intelligent Transportation Systems},
  25\penalty0 (9):\penalty0 10483--10505, 2024.

\bibitem[Amirkhani et~al.(2025)Amirkhani, Allili, and
  Lapointe]{amirkhani2025cracksight}
Dariush Amirkhani, Mohand~Sa{\"\i}d Allili, and Jean-Fran{\c{c}}ois Lapointe.
\newblock {CrackSight}: An efficient crack segmentation model in varying
  acquisition ranges and complex backgrounds.
\newblock \emph{IEEE Transactions on Automation Science and Engineering},
  22:\penalty0 19197--19214, 2025.

\bibitem[Aung et~al.(2026)Aung, Kumwilaisak, Maneemool, Suthonadisonwong, and
  Saetun]{Aung26}
Hein~Thura Aung, Wuttipong Kumwilaisak, Suttiphak Maneemool, Nicharee
  Suthonadisonwong, and Krit Saetun.
\newblock {CrackNet-GNN}: Unsupervised crack detection in concrete structures
  via depth-based segmentation and graph neural networks.
\newblock \emph{IEEE Transactions on Industrial Informatics}, 22\penalty0
  (6):\penalty0 4980--4991, 2026.

\bibitem[Barisin et~al.(2024)Barisin, Schladitz, and Redenbach]{riesznet}
Tin Barisin, Katja Schladitz, and Claudia Redenbach.
\newblock {Riesz} networks: Scale-invariant neural networks in a single forward
  pass.
\newblock \emph{Journal of Mathematical Imaging and Vision}, 66:\penalty0
  246--270, 2024.

\bibitem[Bruna and Mallat(2013)]{bruna_scattering}
Joan Bruna and St{\'e}phane Mallat.
\newblock Invariant scattering convolution networks.
\newblock \emph{IEEE Transactions on Pattern Analysis and Machine
  Intelligence}, 35\penalty0 (8):\penalty0 1872--1886, 2013.

\bibitem[Cheng et~al.(2021)Cheng, Zhao, Guo, Xu, and Guo]{jtfn}
Mingfei Cheng, Kaili Zhao, Xuhong Guo, Yajing Xu, and Jun Guo.
\newblock Joint topology-preserving and feature-refinement network for
  curvilinear structure segmentation.
\newblock In \emph{Proceedings of the IEEE/CVF International Conference on
  Computer Vision (ICCV)}, pages 7147--7156, 2021.

\bibitem[Elfwing et~al.(2018)Elfwing, Uchibe, and Doya]{silu}
Stefan Elfwing, Eiji Uchibe, and Kenji Doya.
\newblock Sigmoid-weighted linear units for neural network function
  approximation in reinforcement learning.
\newblock \emph{Neural Networks}, 107:\penalty0 3--11, 2018.

\bibitem[Felsberg and Sommer(2001)]{felsberg_monogenic}
Michael Felsberg and Gerald Sommer.
\newblock The monogenic signal.
\newblock \emph{IEEE Transactions on Signal Processing}, 49\penalty0
  (12):\penalty0 3136--3144, 2001.

\bibitem[Field(1987)]{field_loggabor}
David~J. Field.
\newblock Relations between the statistics of natural images and the response
  properties of cortical cells.
\newblock \emph{Journal of the Optical Society of America A}, 4\penalty0
  (12):\penalty0 2379--2394, 1987.

\bibitem[Finlayson et~al.(2006)Finlayson, Hordley, Lu, and Drew]{finlayson2006}
Graham~D. Finlayson, Steven~D. Hordley, Cheng Lu, and Mark~S. Drew.
\newblock On the removal of shadows from images.
\newblock \emph{IEEE Transactions on Pattern Analysis and Machine
  Intelligence}, 28\penalty0 (1):\penalty0 59--68, 2006.

\bibitem[Frangi et~al.(1998)Frangi, Niessen, Vincken, and
  Viergever]{frangi1998}
Alejandro~F. Frangi, Wiro~J. Niessen, Koen~L. Vincken, and Max~A. Viergever.
\newblock Multiscale vessel enhancement filtering.
\newblock In \emph{Medical Image Computing and Computer-Assisted Intervention
  (MICCAI)}, pages 130--137, 1998.

\bibitem[Freeman and Adelson(1991)]{freeman1991steerable}
William~T. Freeman and Edward~H. Adelson.
\newblock The design and use of steerable filters.
\newblock \emph{IEEE Transactions on Pattern Analysis and Machine
  Intelligence}, 13\penalty0 (9):\penalty0 891--906, 1991.

\bibitem[Gauthier et~al.(2022)Gauthier, Th{\'e}rien, Als{\`e}ne-Racicot,
  Chaudhary, Rish, Belilovsky, Eickenberg, and Wolf]{gauthier2022parametric}
Shanel Gauthier, Benjamin Th{\'e}rien, Laurent Als{\`e}ne-Racicot, Muawiz
  Chaudhary, Irina Rish, Eugene Belilovsky, Michael Eickenberg, and Guy Wolf.
\newblock Parametric scattering networks.
\newblock In \emph{Proceedings of the IEEE/CVF Conference on Computer Vision
  and Pattern Recognition (CVPR)}, pages 5749--5758, 2022.

\bibitem[Gu et~al.(2025)Gu, Meng, Zheng, Sun, Ji, Ruan, Cao, and
  Ji]{restormixer}
Yubin Gu, Yuan Meng, Kaihang Zheng, Xiaoshuai Sun, Jiayi Ji, Weijian Ruan,
  Liujuan Cao, and Rongrong Ji.
\newblock An efficient and mixed heterogeneous model for image restoration.
\newblock \emph{arXiv preprint arXiv:2504.10967}, 2025.

\bibitem[Gu et~al.(2026)Gu, Hou, Meng, Luo, Ji, and Sun]{crackssm}
Yubin Gu, Boyang Hou, Yuan Meng, Wenting Luo, Jiayi Ji, and Xiaoshuai Sun.
\newblock {CrackSSM}: Reviving {SSMs} for crack segmentation via dynamic
  scanning.
\newblock In \emph{Proceedings of the IEEE/CVF Conference on Computer Vision
  and Pattern Recognition (CVPR)}, pages 10721--10730, 2026.

\bibitem[Hamishebahar et~al.(2022)Hamishebahar, Guan, So, and
  Jo]{Hamishebahar2022}
Younes Hamishebahar, Hong Guan, Stephen So, and Jun Jo.
\newblock A comprehensive review of deep learning-based crack detection
  approaches.
\newblock \emph{Applied Sciences}, 12\penalty0 (3):\penalty0 1374, 2022.

\bibitem[Hatamizadeh and Kautz(2025)]{mambavision}
Ali Hatamizadeh and Jan Kautz.
\newblock {MambaVision}: A hybrid mamba-transformer vision backbone.
\newblock In \emph{Proceedings of the IEEE/CVF Conference on Computer Vision
  and Pattern Recognition (CVPR)}, pages 25261--25270, 2025.

\bibitem[Jacobsen et~al.(2016)Jacobsen, van Gemert, Lou, and
  Smeulders]{jacobsen2016structured}
J{\"o}rn-Henrik Jacobsen, Jan van Gemert, Zhongyu Lou, and Arnold W.~M.
  Smeulders.
\newblock Structured receptive fields in {CNNs}.
\newblock In \emph{Proceedings of the IEEE Conference on Computer Vision and
  Pattern Recognition (CVPR)}, pages 2610--2619, 2016.

\bibitem[Jing et~al.(2024)Jing, Huan, Wang, Huang, Xu, and
  Zhang]{jing2024complex}
Xin Jing, Yixuan Huan, Yu Wang, Ruixian Huang, Yang Xu, and Qiangqiang Zhang.
\newblock Complex crack segmentation and quantitative evaluation of engineering
  materials based on deep learning methods.
\newblock \emph{IEEE Access}, 12:\penalty0 41396--41412, 2024.

\bibitem[Katsamenis et~al.(2023)Katsamenis, Protopapadakis, Bakalos,
  Varvarigos, Doulamis, Doulamis, and Voulodimos]{crackmap}
Iason Katsamenis, Eftychios Protopapadakis, Nikolaos Bakalos, Andreas
  Varvarigos, Anastasios Doulamis, Nikolaos Doulamis, and Athanasios
  Voulodimos.
\newblock A few-shot attention recurrent residual {U-Net} for crack
  segmentation.
\newblock In \emph{International Symposium on Visual Computing (ISVC)}, pages
  199--209, 2023.

\bibitem[Kirillov et~al.(2023)Kirillov, Mintun, Ravi, Mao, Rolland, Gustafson,
  Xiao, Whitehead, Berg, Lo, Doll{\'a}r, and Girshick]{kirillov2023segment}
Alexander Kirillov, Eric Mintun, Nikhila Ravi, Hanzi Mao, Chloe Rolland, Laura
  Gustafson, Tete Xiao, Spencer Whitehead, Alexander~C. Berg, Wan-Yen Lo, Piotr
  Doll{\'a}r, and Ross Girshick.
\newblock Segment anything.
\newblock In \emph{Proceedings of the IEEE/CVF International Conference on
  Computer Vision (ICCV)}, pages 4015--4026, 2023.

\bibitem[Kovesi(1999)]{kovesi_pc}
Peter Kovesi.
\newblock Image features from phase congruency.
\newblock \emph{Videre: Journal of Computer Vision Research}, 1\penalty0
  (3):\penalty0 1--26, 1999.

\bibitem[Lai et~al.(2024)Lai, Tian, Chen, Li, Yuan, Liu, and Jia]{lai2024lisa}
Xin Lai, Zhuotao Tian, Yukang Chen, Yanwei Li, Yuhui Yuan, Shu Liu, and Jiaya
  Jia.
\newblock {LISA}: Reasoning segmentation via large language model.
\newblock In \emph{Proceedings of the IEEE/CVF Conference on Computer Vision
  and Pattern Recognition (CVPR)}, pages 9579--9589, 2024.

\bibitem[Lang et~al.(2024)Lang, Yuan, Chen, Ding, Lu, and Zhang]{Lang2024}
Hong Lang, Ye Yuan, Jiang Chen, Shuo Ding, Jian~John Lu, and Yong Zhang.
\newblock Augmented concrete crack segmentation: Learning complete
  representation to defend background interference in concrete pavements.
\newblock \emph{IEEE Transactions on Instrumentation and Measurement},
  73:\penalty0 1--13, 2024.

\bibitem[Li et~al.(2024{\natexlab{a}})Li, Yang, Ma, Wang, Wang, Tian, and
  Qi]{carnet}
Kai Li, Jie Yang, Siwei Ma, Bo Wang, Shanshe Wang, Yingjie Tian, and Zhiquan
  Qi.
\newblock Rethinking lightweight convolutional neural networks for efficient
  and high-quality pavement crack detection.
\newblock \emph{IEEE Transactions on Intelligent Transportation Systems},
  25\penalty0 (1):\penalty0 237--250, 2024{\natexlab{a}}.

\bibitem[Li et~al.(2024{\natexlab{b}})Li, Wang, Fan, Huang, Zhu, and
  Zhuang]{ournet}
Pei Li, Meng Wang, Zhun Fan, Han Huang, Guomin Zhu, and Jia Zhuang.
\newblock {OUR-Net}: A multi-frequency network with octave max unpooling and
  octave convolution residual block for pavement crack segmentation.
\newblock \emph{IEEE Transactions on Intelligent Transportation Systems},
  25\penalty0 (10):\penalty0 13833--13848, 2024{\natexlab{b}}.

\bibitem[Li et~al.(2023)Li, Yin, and Zhang]{Li2023}
Zhaohui Li, Cheng Yin, and Xin Zhang.
\newblock Crack segmentation extraction and parameter calculation of asphalt
  pavement based on image processing.
\newblock \emph{Sensors}, 23\penalty0 (22):\penalty0 9161, 2023.

\bibitem[Liu et~al.(2023)Liu, Yang, Miao, Mertz, and Kong]{Liu2023}
Huajun Liu, Jing Yang, Xiangyu Miao, Christoph Mertz, and Hui Kong.
\newblock {CrackFormer} network for pavement crack segmentation.
\newblock \emph{IEEE Transactions on Intelligent Transportation Systems},
  24\penalty0 (9):\penalty0 9240--9252, 2023.

\bibitem[Liu et~al.(2025)Liu, Jia, Shi, Cheng, and Chen]{scsegamba}
Hui Liu, Chen Jia, Fan Shi, Xu Cheng, and Shengyong Chen.
\newblock {SCSegamba}: Lightweight structure-aware vision mamba for crack
  segmentation in structures.
\newblock In \emph{Proceedings of the IEEE/CVF Conference on Computer Vision
  and Pattern Recognition (CVPR)}, pages 29406--29416, 2025.

\bibitem[Liu et~al.(2026)Liu, Zhao, Chen, and Zhang]{rift}
Shipeng Liu, Liang Zhao, Dengfeng Chen, and Weihua Zhang.
\newblock Rethinking efficient crack segmentation with task-aligned
  structural-directional modeling.
\newblock arXiv:2605.31048, 2026.

\bibitem[Liu et~al.(2019)Liu, Yao, Lu, Xie, and Li]{deepcrack_liu}
Yahui Liu, Jian Yao, Xiaohu Lu, Renping Xie, and Li Li.
\newblock {DeepCrack}: A deep hierarchical feature learning architecture for
  crack segmentation.
\newblock \emph{Neurocomputing}, 338:\penalty0 139--153, 2019.

\bibitem[Liu et~al.(2024)Liu, Tian, Zhao, Yu, Xie, Wang, Ye, Jiao, and
  Liu]{vmamba}
Yue Liu, Yunjie Tian, Yuzhong Zhao, Hongtian Yu, Lingxi Xie, Yaowei Wang,
  Qixiang Ye, Jianbin Jiao, and Yunfan Liu.
\newblock {VMamba}: Visual state space model.
\newblock In \emph{Advances in Neural Information Processing Systems
  (NeurIPS)}, pages 103031--103063, 2024.

\bibitem[Loshchilov and Hutter(2019)]{adamw}
Ilya Loshchilov and Frank Hutter.
\newblock Decoupled weight decay regularization.
\newblock In \emph{International Conference on Learning Representations
  (ICLR)}, 2019.

\bibitem[Luan et~al.(2018)Luan, Chen, Zhang, Han, and Liu]{luan2018gabor}
Shangzhen Luan, Chen Chen, Baochang Zhang, Jungong Han, and Jianzhuang Liu.
\newblock {Gabor} convolutional networks.
\newblock \emph{IEEE Transactions on Image Processing}, 27\penalty0
  (9):\penalty0 4357--4366, 2018.

\bibitem[L{\"u}ddecke and Ecker(2022)]{luddecke2022image}
Timo L{\"u}ddecke and Alexander Ecker.
\newblock Image segmentation using text and image prompts.
\newblock In \emph{Proceedings of the IEEE/CVF Conference on Computer Vision
  and Pattern Recognition (CVPR)}, pages 7086--7096, 2022.

\bibitem[Ma et~al.(2024)Ma, Fan, and Xie]{ma2024upcracknet}
Nachuan Ma, Rui Fan, and Lihua Xie.
\newblock {UP-CrackNet}: Unsupervised pixel-wise road crack detection via
  adversarial image restoration.
\newblock \emph{IEEE Transactions on Intelligent Transportation Systems},
  25\penalty0 (10):\penalty0 13926--13936, 2024.

\bibitem[Mallat(2012)]{mallat_scattering}
St{\'e}phane Mallat.
\newblock Group invariant scattering.
\newblock \emph{Communications on Pure and Applied Mathematics}, 65\penalty0
  (10):\penalty0 1331--1398, 2012.

\bibitem[Oyallon et~al.(2017)Oyallon, Belilovsky, and
  Zagoruyko]{oyallon_hybrid}
Edouard Oyallon, Eugene Belilovsky, and Sergey Zagoruyko.
\newblock Scaling the scattering transform: Deep hybrid networks.
\newblock In \emph{Proceedings of the IEEE International Conference on Computer
  Vision (ICCV)}, pages 5618--5627, 2017.

\bibitem[Pu et~al.(2021)Pu, Huang, Guan, and Ling]{rindnet}
Mengyang Pu, Yaping Huang, Qingji Guan, and Haibin Ling.
\newblock {RINDNet}: Edge detection for discontinuity in reflectance,
  illumination, normal and depth.
\newblock In \emph{Proceedings of the IEEE/CVF International Conference on
  Computer Vision (ICCV)}, pages 6879--6888, 2021.

\bibitem[Ronneberger et~al.(2015)Ronneberger, Fischer, and Brox]{unet}
Olaf Ronneberger, Philipp Fischer, and Thomas Brox.
\newblock {U-Net}: Convolutional networks for biomedical image segmentation.
\newblock In \emph{Medical Image Computing and Computer-Assisted Intervention
  (MICCAI)}, pages 234--241, 2015.

\bibitem[Shi et~al.(2016)Shi, Caballero, Husz{\'a}r, Totz, Aitken, Bishop,
  Rueckert, and Wang]{pixelshuffle}
Wenzhe Shi, Jose Caballero, Ferenc Husz{\'a}r, Johannes Totz, Andrew~P. Aitken,
  Rob Bishop, Daniel Rueckert, and Zehan Wang.
\newblock Real-time single image and video super-resolution using an efficient
  sub-pixel convolutional neural network.
\newblock In \emph{Proceedings of the IEEE Conference on Computer Vision and
  Pattern Recognition (CVPR)}, pages 1874--1883, 2016.

\bibitem[Sifre and Mallat(2013)]{sifre_rotation}
Laurent Sifre and St{\'e}phane Mallat.
\newblock Rotation, scaling and deformation invariant scattering for texture
  discrimination.
\newblock In \emph{Proceedings of the IEEE Conference on Computer Vision and
  Pattern Recognition (CVPR)}, pages 1233--1240, 2013.

\bibitem[Wu and He(2018)]{groupnorm}
Yuxin Wu and Kaiming He.
\newblock Group normalization.
\newblock In \emph{Proceedings of the European Conference on Computer Vision
  (ECCV)}, pages 3--19, 2018.

\bibitem[Xiang et~al.(2023)Xiang, Guo, Cao, and Deng]{dtrcnet}
Chao Xiang, Jingjing Guo, Ran Cao, and Lu Deng.
\newblock A crack-segmentation algorithm fusing transformers and convolutional
  neural networks for complex detection scenarios.
\newblock \emph{Automation in Construction}, 152:\penalty0 104894, 2023.

\bibitem[Xie et~al.(2021)Xie, Wang, Yu, Anandkumar, Alvarez, and Luo]{Xie2021}
Enze Xie, Wenhai Wang, Zhiding Yu, Anima Anandkumar, Jose~M. Alvarez, and Ping
  Luo.
\newblock {SegFormer}: Simple and efficient design for semantic segmentation
  with transformers.
\newblock In \emph{Advances in Neural Information Processing Systems
  (NeurIPS)}, pages 12077--12090, 2021.

\bibitem[Yang et~al.(2020)Yang, Zhang, Yu, Prokhorov, Mei, and Ling]{crack500}
Fan Yang, Lei Zhang, Sijia Yu, Danil Prokhorov, Xue Mei, and Haibin Ling.
\newblock Feature pyramid and hierarchical boosting network for pavement crack
  detection.
\newblock \emph{IEEE Transactions on Intelligent Transportation Systems},
  21\penalty0 (4):\penalty0 1525--1535, 2020.

\bibitem[Zhang et~al.(2024)Zhang, Chen, Li, and Mao]{zhang2024crackdiff}
Haoyuan Zhang, Ning Chen, Mei Li, and Shanjun Mao.
\newblock The crack diffusion model: An innovative diffusion-based method for
  pavement crack detection.
\newblock \emph{Remote Sensing}, 16\penalty0 (6):\penalty0 986, 2024.

\bibitem[Zhao et~al.(2026)Zhao, Ding, Niu, Sun, and Guo]{mixercseg}
Zilong Zhao, Zhengming Ding, Pei Niu, Wenhao Sun, and Feng Guo.
\newblock {MixerCSeg}: An efficient mixer architecture for crack segmentation
  via decoupled mamba attention.
\newblock In \emph{Proceedings of the IEEE/CVF Conference on Computer Vision
  and Pattern Recognition (CVPR)}, pages 17969--17978, 2026.

\bibitem[Zhong et~al.(2024)Zhong, Ma, Zhang, Xiao, Cheng, and
  Huang]{zhong2024pavement}
Jingtao Zhong, Yuetan Ma, Miaomiao Zhang, Rui Xiao, Guantao Cheng, and Baoshan
  Huang.
\newblock A pavement crack translator for data augmentation and pixel-level
  detection based on weakly supervised learning.
\newblock \emph{IEEE Transactions on Intelligent Transportation Systems},
  25\penalty0 (10):\penalty0 13350--13363, 2024.

\bibitem[Zhu et~al.(2024)Zhu, Liu, Fan, Yuan, Ma, Wang, Sheng, and
  Wang]{camcrack789}
Guijie Zhu, Jiacheng Liu, Zhun Fan, Duan Yuan, Peili Ma, Meihua Wang, Weihua
  Sheng, and Kelvin C.~P. Wang.
\newblock A lightweight encoder--decoder network for automatic pavement crack
  detection.
\newblock \emph{Computer-Aided Civil and Infrastructure Engineering},
  39\penalty0 (12):\penalty0 1743--1765, 2024.

\bibitem[Zim et~al.(2025)Zim, Iqbal, Al-Huda, Malik, and
  Kuribayashi]{zim2025efficientcracknet}
Abid~Hasan Zim, Aquib Iqbal, Zaid Al-Huda, Asad Malik, and Minoru Kuribayashi.
\newblock {EfficientCrackNet}: A lightweight model for crack segmentation.
\newblock In \emph{Proceedings of the IEEE/CVF Winter Conference on
  Applications of Computer Vision (WACV)}, pages 6279--6289, 2025.

\end{thebibliography}
}

\clearpage
\appendix
\section{Proofs}
\label{app:proofs}

\noindent\textbf{Regularized modulus.}
For a real vector $v$ and a small $\epsilon>0$, the computed paths use
$\abs{v}_\epsilon=\sqrt{\norm{v}_2^2+\epsilon}-\sqrt{\epsilon}$.

\begin{lemma}
\label{lem:modulus}
$\abs{0}_\epsilon=0$, $0\le\norm{v}_2-\abs{v}_\epsilon\le\sqrt{\epsilon}$,
and $v\mapsto\abs{v}_\epsilon$ is $1$-Lipschitz with respect to the Euclidean
norm.
\end{lemma}
\begin{proof}
With $a=\norm{v}_2$, $\sqrt{a^2+\epsilon}\ge a$ and
$\sqrt{a^2+\epsilon}\le a+\sqrt\epsilon$ give
$0\le a+\sqrt\epsilon-\sqrt{a^2+\epsilon}\le\sqrt\epsilon$. The gradient
$v/\sqrt{a^2+\epsilon}$ has norm $a/\sqrt{a^2+\epsilon}<1$, and the function
is continuous at $v=0$, so it is $1$-Lipschitz.
\end{proof}

\subsection{Proof of \cref{prop:exposure}}

\noindent\emph{Part (i).}
Since $\ell,\ell'\ge\delta$, the floor in \cref{eq:logl} is inactive and
$J'=J+\mu_a$ with the constant $\mu_a=\log a$. A replicate or reflect
extension copies image values, so it preserves the offset, and for every
filter with zero sum
\begin{equation*}
(J'\star\psi)(p)=(J\star\psi)(p)+\mu_a\sum_q\psi(q)=(J\star\psi)(p).
\end{equation*}
\emph{OCS.} Each first-order wavelet has zero sum: the real part by its
zero-mean correction, and the imaginary part because it is odd on the
symmetric support; normalization by the $\ell_1$ norm keeps both. Hence $U_b$
is unchanged, and every quantity of \cref{eq:u1,eq:ocs} and of the
normalization is a function of $U_b$.
\emph{MMP.} Block averaging is a convex combination, so it preserves the
offset, and so does the reflect extension. The Fourier transform of a
constant is supported at $\nu=0$, where $\hat g_s(0)=0$. Thus $e_s$ and
$o_s=\mathcal{R}e_s$ are unchanged, and all $14$ channels are functions of
$(e_s,o_s)_s$.

\noindent\emph{Part (ii).}
Write $J'=J+\Lambda$ with $\Lambda=\log a$, which is $G$-Lipschitz. The
replicate extension of $\Lambda$ is $\Lambda\circ\mathrm{clamp}$, where
$\mathrm{clamp}$ maps each coordinate to the nearest point of the image
rectangle. This is the nearest-point projection onto a convex set and is
non-expansive, so $\Lambda\circ\mathrm{clamp}$ is $G$-Lipschitz. Using
$\sum_q\psi(q)=0$,
\begin{equation*}
(\Lambda\star\psi)(p)=\sum_q\psi(q)\big(\Lambda(\mathrm{clamp}(p-q))-\Lambda(\mathrm{clamp}(p))\big),
\end{equation*}
hence $\abs{(\Lambda\star\psi)(p)}\le G\sum_q\norm{q}_2\abs{\psi(q)}=G\,M_1(\psi)$.
Since the regularized modulus is $1$-Lipschitz (\cref{lem:modulus}),
$\big\lvert\abs{J'\star\psi}_\epsilon-\abs{J\star\psi}_\epsilon\big\rvert\le\lvert\Lambda\star\psi\rvert\le G\,M_1(\psi)$
pointwise. The same argument applies to reflect extension, because folding a
coordinate at the border is also non-expansive. \qed

\subsection{Proof of \cref{prop:parity}}

We work in the continuous domain, with Fourier transforms in the sense of
tempered distributions, and write $q_s=\norm{o_s}_2$. Translate so that
$p_0=0$. Since $J_2(p)=h(\ip{p}{n})$ varies only along $n$, its Fourier
transform is supported on the line $\{tn: t\in\R\}$. On this line the radial
filter $\hat g_s(\abs{t})$ is a real, even function of $t$ that vanishes at
$t=0$, so it acts on the profile as a one-dimensional real, even, zero-mean
filter $\tilde g_s$, and $e_s(p)=(h*\tilde g_s)(\ip{p}{n})$. On the same line
the Riesz multiplier equals $-i\,tn/\abs{t}=n\,(-i\operatorname{sgn}t)$, that
is, $n$ times the multiplier of the Hilbert transform $\mathcal{H}$. Hence
$o_s(p)=n\,\mathcal{H}[h*\tilde g_s](\ip{p}{n})$, and $q_s$ is the absolute
value of this Hilbert transform.

\noindent\emph{(i)} If $h$ is even, so is $h*\tilde g_s$. The Hilbert
transform maps even functions to odd functions, and a continuous odd function
vanishes at the origin, so $o_s(0)=0$. Then $\chi_s(0)\to1$ whenever
$e_s(0)\neq0$, and $D_s(0)=(-e_s)_+/\abs{e_s}$ in the limit, which is $1$ if
$e_s(0)<0$ and $0$ if $e_s(0)>0$.

\noindent\emph{(ii)} Write $h=h(0)+h_{\mathrm{o}}$ with $h_{\mathrm{o}}$ odd.
The constant is removed because $\tilde g_s$ has zero mean, and
$h_{\mathrm{o}}*\tilde g_s$ is odd, so $e_s(0)=0$. Then $A_s(0)=q_s(0)$ in the
limit, and when $q_s(0)\neq0$, $\chi_s(0)\to-1$ and $D_s(0)\to-1$.

\noindent\emph{(iii)} By the triangle inequality in $\R^3$,
$\norm{\sum_sF_s}_2\le\sum_s\norm{F_s}_2$, with equality if and only if the
non-zero $F_s$ are positive multiples of one vector.

\noindent\emph{Invariances.} $\hat g_s$ is radial and the Riesz transform
rotates as a vector, so none of the values above depends on $n$. Under
$J\mapsto\lambda J+\mu$ with $\lambda>0$ the offset is removed as in
\cref{prop:exposure} and $F_s\mapsto\lambda F_s$; $\chi_s$, $\mathrm{PC}$, and
$D$ are homogeneous of degree zero, so they are unchanged in the limit of
vanishing stabilizers. \qed

\smallskip\noindent\emph{Remark.} The proposition is a pointwise statement
before the block averaging onto the quarter grid. Across a line or an edge the
local phase rotates, so the ratios take their extreme values at the center
and oscillate next to it (\cref{fig:lineedge}). A dark profile much narrower
than the wavelength of a band-pass filter gives a negative even response at
its center, because $\tilde g_s(0)=\int\hat g_s(\abs{t})\,\mathrm{d}t>0$; the
band-pass scales are therefore placed above the width of the cracks of
interest.

\subsection{Proof of \cref{prop:direction}}

Use coordinates $t_\tpar=\ip{q}{d}$ and $t_\perp=\ip{q}{d^\perp}$. The
second-order window is a product
$w_d=\mathcal{G}_{\tpar}(t_\tpar)\,\mathcal{G}_{\perp}(t_\perp)$ of two
centered Gaussians, $\phi_d=w_d/\int w_d$, and
$\psi_d\propto\phi_d\,(e^{i\omega t_\tpar}-\beta_d)$ with
$\beta_d=\int\phi_d\,e^{i\omega t_\tpar}$. Because the window factorizes,
\begin{equation*}
\beta_d=\frac{\int \mathcal{G}_{\tpar}(t)\,e^{i\omega t}\,\mathrm{d}t}{\int \mathcal{G}_{\tpar}(t)\,\mathrm{d}t},
\end{equation*}
and every line integral of $\psi_d$ along $d$ vanishes: for all $t_\perp$,
\begin{equation*}
\int\!\psi_d\,\mathrm{d}t_\tpar
\propto \mathcal{G}_{\perp}(t_\perp)\Big(\!\int\! \mathcal{G}_{\tpar} e^{i\omega t}\mathrm{d}t-\beta_d\!\int\! \mathcal{G}_{\tpar}\mathrm{d}t\Big)=0 .
\end{equation*}
Subtracting from $u$ its value at the foot of each line therefore changes
nothing,
\begin{equation*}
(u\star\psi_d)(p)=\iint\psi_d(t_\tpar,t_\perp)\,\Delta_p(t_\tpar,t_\perp)\,\mathrm{d}t_\tpar\,\mathrm{d}t_\perp ,
\end{equation*}
with $\Delta_p=u(p-t_\tpar d-t_\perp d^\perp)-u(p-t_\perp d^\perp)$. By the
mean value theorem $\abs{\Delta_p}\le\abs{t_\tpar}\,\norm{\partial_du}_\infty$,
which gives \cref{eq:dirbound}. If $u$ is invariant along $d$, then
$\Delta_p\equiv0$.

For the last claim, let $u(p)=\bar u(\ip{p-p_0}{d^\perp})$ with $\bar u$ even
and non-increasing in $\abs{\cdot}$. Across $d$, the filter $\phi_d$ has the
narrow width $\sigma_\perp$ and $\phi_{d^\perp}$ has the wide width
$\sigma_\tpar>\sigma_\perp$. With $\upsilon$ a standard normal variable,
$(u\star\phi_d)(p_0)=\mathbb{E}\,\bar u(\sigma_\perp\abs{\upsilon})\ge
\mathbb{E}\,\bar u(\sigma_\tpar\abs{\upsilon})=(u\star\phi_{d^\perp})(p_0)$. \qed

\subsection{Proof of \cref{prop:stable}}

\noindent\emph{(i)} Let $\Delta=\norm{J-J'}_\infty$. The extension does not
increase $\Delta$. Every first-order wavelet has unit $\ell_1$ norm, so
$\abs{((J-J')\star\psi_{j,k})(p)}\le\Delta$ by Young's inequality, and the
modulus is $1$-Lipschitz, so $\norm{U_b-U_b'}_\infty\le\Delta$. Block
averaging is a convex combination, hence $\norm{u_b-u_b'}_\infty\le\Delta$.
The low-pass $\phi_d$ is non-negative with unit sum, which gives the bound for
$m_b^{\tpar}$ and $m_b^{\perp}$; the band-pass $\psi_d$ has unit $\ell_1$ norm
and is followed by a modulus, which gives the bound for $s_b^{\tpar}$ and
$s_b^{\perp}$.

\noindent\emph{(ii)} By \cref{prop:exposure}(i) the offset $\mu$ does not
change $J\star\psi_{j,k}$. Convolution is linear and, for $\epsilon\to0$, the
modulus is positively homogeneous, so all four coefficients are multiplied by
$\lambda$, and so is the root-mean-square of the branch envelope. When the
floor and the clipping are inactive, the normalized values are unchanged.
Finally $\lambda J+\mu=\log(e^{\mu}\ell^{\lambda})$ when the floor $\delta$ is
inactive, so the transformation is $\ell\mapsto a\,\ell^{\lambda}$ with
$a=e^{\mu}$. \qed

\section{The computed paths on synthetic inputs}
\label{app:visual}

\begin{figure*}[t]
\centering
\includegraphics[width=0.98\textwidth]{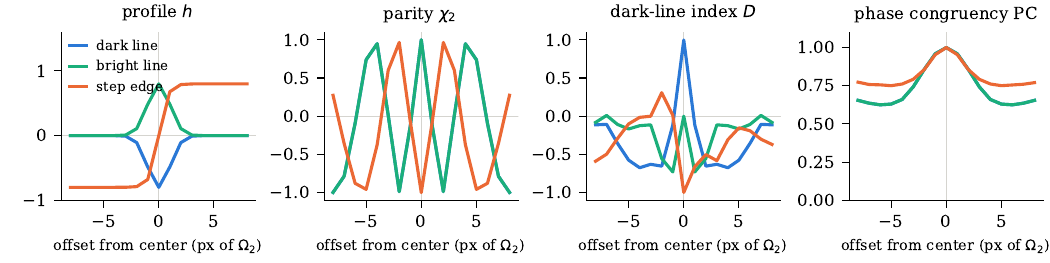}
\caption{\cref{prop:parity} on the implementation: half-resolution responses
across a dark line, a bright line, and a step edge (the two lines have the
same parity, so one parity curve hides the other). At the center the three
profiles take the values of the proposition: $\chi_s=+1,+1,-1$ and
$D=+1,0,-1$, with $\mathrm{PC}\approx1$. Away from the center the local phase
rotates and the ratios oscillate.}
\label{fig:lineedge}
\end{figure*}

\begin{figure}[t]
\centering
\includegraphics[width=\linewidth]{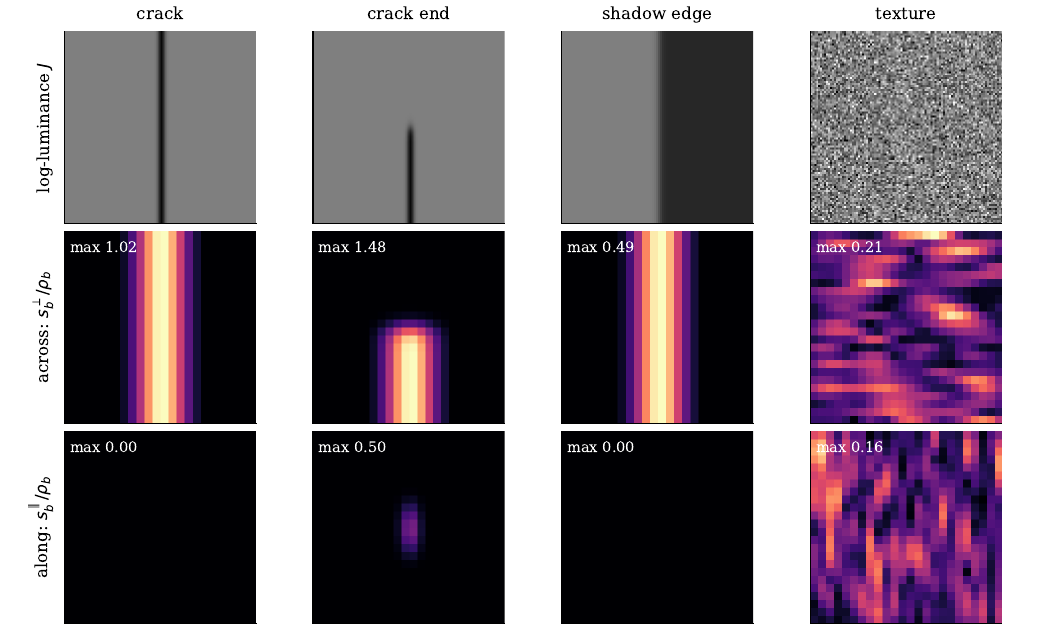}
\caption{\cref{prop:direction} on the implementation, for the branch whose
normal is horizontal. Top: synthetic log-luminance. Middle and bottom:
normalized second-order moduli across and along the branch orientation, with
their maxima. A straight crack and a straight shadow border are both
invariant along the tangent, so the along-tangent coefficient vanishes on
both; it responds at a crack end and on texture. The crack and the shadow
border are told apart by the parity and dark-line channels of the MMP
(\cref{fig:lineedge}).}
\label{fig:alongacross}
\end{figure}

\cref{fig:lineedge,fig:alongacross} show the two computed paths on synthetic
inputs. On the line-and-edge profiles, the MMP returns the values of
\cref{prop:parity} at the center of each structure. On the synthetic image of
\cref{fig:alongacross}, the along-tangent coefficient of OCS is zero on the
straight crack and on the straight shadow border and rises only at the end of
the crack and on texture, as \cref{prop:direction} predicts.

\section{All benchmark runs}
\label{app:allruns}

\cref{tab:allruns} lists the $24$ individual runs behind \cref{tab:benchmark} and \cref{tab:std} their standard deviations over the three seeds. Every run is above the best published row on all four metrics of its dataset. The best published row is MixerCSeg in every column except the OIS of CrackMap, where U-Net has $.7865$.

\begin{table*}[t]
\centering
\caption{All $24$ benchmark runs (official script). Seeds $17$ / $29$ / $43$.}
\label{tab:allruns}
\setlength{\tabcolsep}{5pt}
\small
\begin{tabular}{@{}llcccc@{}}
\toprule
Dataset & Model & mIoU & ODS & OIS & F1\\
\midrule
DeepCrack & CondScat-24 & .9205 / .9226 / .9222 & .9159 / .9184 / .9177 & .9243 / .9289 / .9229 & .9250 / .9235 / .9292\\
DeepCrack & CondScat-96 & .9268 / .9254 / .9252 & .9230 / .9215 / .9211 & .9309 / .9318 / .9307 & .9325 / .9277 / .9310\\
CamCrack789 & CondScat-24 & .8555 / .8554 / .8557 & .8321 / .8318 / .8324 & .8426 / .8413 / .8459 & .8451 / .8444 / .8463\\
CamCrack789 & CondScat-96 & .8681 / .8689 / .8685 & .8490 / .8501 / .8495 & .8600 / .8590 / .8610 & .8617 / .8619 / .8632\\
CrackMap & CondScat-24 & .8230 / .8226 / .8248 & .7937 / .7930 / .7962 & .8003 / .8003 / .8032 & .7952 / .7943 / .7974\\
CrackMap & CondScat-96 & .8341 / .8352 / .8343 & .8088 / .8102 / .8091 & .8175 / .8184 / .8178 & .8089 / .8115 / .8085\\
Crack500 & CondScat-24 & .7919 / .7927 / .7934 & .7432 / .7449 / .7460 & .7575 / .7605 / .7622 & .7856 / .7867 / .7879\\
Crack500 & CondScat-96 & .7984 / .7985 / .7972 & .7525 / .7534 / .7516 & .7650 / .7669 / .7668 & .7945 / .7941 / .7925\\
\bottomrule
\end{tabular}
\end{table*}

\begin{table}[t]
\centering
\caption{Standard deviation over the three seeds (benchmark rule).}
\label{tab:std}
\setlength{\tabcolsep}{4pt}
\small
\begin{tabular}{@{}llcccc@{}}
\toprule
Dataset & Width & mIoU & ODS & OIS & F1\\
\midrule
DeepCrack & 24 & .0011 & .0013 & .0031 & .0029\\
 & 96 & .0009 & .0010 & .0006 & .0025\\
CamCrack789 & 24 & .0002 & .0003 & .0024 & .0010\\
 & 96 & .0004 & .0006 & .0010 & .0008\\
CrackMap & 24 & .0012 & .0017 & .0017 & .0016\\
 & 96 & .0006 & .0007 & .0005 & .0016\\
Crack500 & 24 & .0007 & .0014 & .0024 & .0011\\
 & 96 & .0007 & .0009 & .0010 & .0010\\
\bottomrule
\end{tabular}
\end{table}

\end{document}